%% file: main.tex
\documentclass[a4paper]{cas-sc}
\usepackage[authoryear]{natbib}
\usepackage{tabularx}
\usepackage{amsthm}
\usepackage{textcomp}
\usepackage{placeins}
\usepackage{needspace}
\newcommand{\scorestd}[2]{\makebox[2.2em][r]{#1}{\fontsize{4.6}{5.0}\selectfont\makebox[2.4em][l]{$\pm$#2}}}
\newcolumntype{Y}{>{\centering\arraybackslash}X}
\theoremstyle{plain}
\newtheorem{theorem}{Theorem}
\newtheorem{proposition}[theorem]{Proposition}
\theoremstyle{remark}

\theoremstyle{definition}

\ExplSyntaxOn
\cs_new_eq:NN \savedprintorcid \printorcid
\RenewDocumentCommand \printorcid {} {\seq_if_empty:NF \g_stm_orcid_seq {\savedprintorcid}}
\bool_gset_true:N \g_stm_nologo_bool
\ExplSyntaxOff

\makeatletter
\@fleqnfalse
\@mathmargin\@centering
\makeatother
\makeatletter
\ExplSyntaxOn
\cs_set:Npn \__cas_head: {}
\cs_set:Npn \__first_head: {}
\NewDocumentCommand \wrapcaptionstyle {} {
  \dim_set:Nn \l_fig_width_dim {\linewidth}
  \__reset_fig:
  \cs_set_eq:NN \@makecaption \__make_fig_caption:nn
}
\ExplSyntaxOff
\makeatother
\begin{document}
\shorttitle{}
\pagestyle{cas}
\shortauthors{J. Yu et al.}
\title[mode=title]{CS-LoRA: Gradient-Guided Channel Aggregation and Sparse Output Mapping for Low-Rank Adaptation}
\input{authors}

\begin{abstract}
Low-rank adaptation (LoRA) is widely used for parameter-efficient fine-tuning of foundation models. Existing variants primarily improve efficiency through factor freezing, parameter sharing, or rank-level allocation, yet still rely on dense, unstructured input projections and output mappings. We observe two phenomena: input channels with similar update patterns exhibit stable relationships, whereas input--output dependency energy is concentrated in a small subset of output interactions. Motivated by these phenomena, we propose Channel-Structured Interaction LoRA (CS-LoRA), a structured adaptation framework that reorganizes low-rank updates through input aggregation and output selection. Using a calibration set, CS-LoRA extracts task-gradient signatures for input channels and groups channels with similar update patterns into shared rank slots. To mitigate the representational constraint imposed by mutually exclusive assignment, it further introduces overlapping channel assignment, which allows each input channel to connect to multiple rank slots through normalized weights. Row-energy normalization is subsequently applied to balance the activation scales across slots. On the output side, CS-LoRA estimates the importance of individual output-mapping parameters during a dense warm-up phase and selectively removes low-contribution entries. Across 42 experiments spanning GLUE-based language understanding, mathematical and commonsense reasoning, and ViT-based image classification, CS-LoRA reduces the number of trainable parameters by 74.7\%--83.3\% relative to standard LoRA while consistently outperforming it, achieving average-score improvements of 0.16--0.67 percentage points across the evaluated language, reasoning, mathematical, and vision benchmarks. The code is available at \url{https://github.com/yu13424174161-dotcom/CS-LoRA}.
\end{abstract}

\maketitle

\section{Introduction}\label{sec1}
Large language models have demonstrated strong performance across a broad range of downstream applications, including natural language understanding, text generation, mathematical reasoning, and knowledge-based question answering. Several fine-tuning strategies have been developed to adapt pretrained models to specific downstream tasks, ranging from full-parameter fine-tuning to parameter-efficient fine-tuning. Full-parameter fine-tuning offers substantial flexibility because all model parameters can be adjusted. Nevertheless, it requires gradients and optimizer states for the entire model and entails considerable memory and storage overhead. Maintaining a separate fully fine-tuned model for each downstream task also complicates deployment and model management. Consequently, reducing the number of task-specific parameters while preserving downstream performance has become a central objective in large-model adaptation~\citep{vaswani2017attention,devlin2019bert,brown2020language,raffel2020exploring,houlsby2019parameter,ben-zaken2022bitfit,li2021prefix,lester2021power,liu2022fewshot}.
Parameter-efficient fine-tuning limits the set of trainable parameters during adaptation. Low-rank adaptation (LoRA) is one of the most widely adopted methods in this family~\citep{hu2021lora}. It freezes the pretrained weights and parameterizes the task-specific weight update as the product of two low-rank matrices \(\Delta W = BA\), where the input-side matrix \(A\) projects the input features into a low-rank space, and the output-side matrix \(B\) maps the resulting representation back to the output space. By training only these auxiliary matrices, LoRA substantially reduces the number of task-specific trainable parameters, with minimal additional memory and storage overhead, and has achieved strong performance across a wide variety of downstream tasks.

Since the introduction of LoRA, numerous variants have been proposed to improve its parameterization, optimization behavior, representational capacity, and deployment efficiency. Some methods reduce the trainable parameter space by freezing, sharing, or reusing part of the low-rank factors. LoRA-FA~\citep{zhang2023lorafa}, for example, freezes one factor and optimizes only the other, thereby reducing the activation memory associated with adapter training. MiSS~\citep{kang2024miss} and Uni-LoRA~\citep{li2025unilora} explore matrix sharing across weight shards, layers, or adaptation modules, reducing repeated storage of structurally similar parameters.
Other approaches focus on the capacity and optimization of low-rank updates under constrained parameter and memory budgets. AdaLoRA~\citep{zhang2023adalora} dynamically allocates rank budgets across modules according to parameter importance, whereas SoRA~\citep{ding2023sora} uses sparse gates to select effective rank components. DoRA~\citep{liu2024dora} decomposes weight adaptation into magnitude and directional components to better model changes in pretrained weights. PiSSA~\citep{meng2024pissa} initializes the low-rank factors from the principal singular components of the pretrained matrix, and QLoRA~\citep{dettmers2023qlora} combines low-rank adaptation with low-bit quantization of the backbone model. Collectively, these studies show that the effectiveness of LoRA depends not only on the nominal rank, but also on how the low-rank factors are initialized, allocated, shared, and optimized.

\begin{figure}[pos=htbp]
    \centering
    \includegraphics[width=0.98\textwidth]{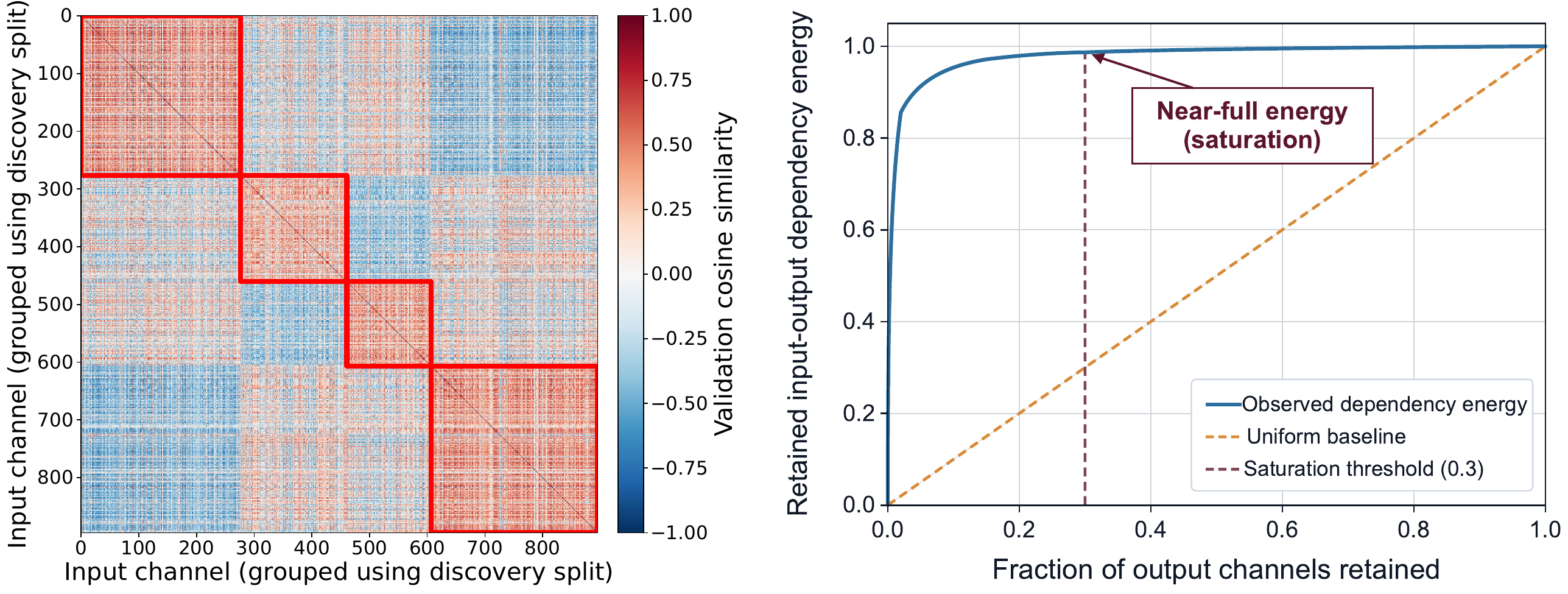}
    \caption{(a) Held-out cosine similarity of all 896 input-channel gradient signatures on Math10K. Channels are reordered by discovery-split groups, with red boxes delineating the diagonal clusters. (b) Cumulative input--output dependency energy versus the retained fraction of output channels. The vertical dashed line marks the $0.3$ retention threshold relative to the uniform baseline.}
    \label{fig:motivation}
\end{figure}

Despite these advances, most LoRA variants still follow a uniform, unstructured paradigm that parameterizes both input projection and output mapping with dense matrices $A$ and $B$. Specifically, a dense $A$ independently couples every input channel to all rank slots, forcing inter-channel correlations to be learned implicitly and redundantly parameterizing co-varying channels under a fixed budget. Likewise, a dense $B$ allocates unconstrained weights to every rank-to-output entry, expending parameters and optimizer states on uninformative interactions. This uniform parameterization motivates two natural questions: (1) Do input channels exhibit stable, task-induced update correlations across unseen samples that justify shared low-rank pathways? (2) Is input--output dependency energy evenly distributed across output channels, or heavily concentrated in a small subset?

To examine these questions, we conduct two diagnostic experiments across disjoint discovery and held-out splits. On the input side, we group channels using task-gradient signatures extracted from the discovery split, recompute pairwise cosine similarities on the held-out split, and reorder the similarity matrix according to the discovery-stage grouping. As shown in Fig.~\ref{fig:motivation}(a), the results are clear: pronounced block-diagonal high-similarity patterns emerge while cross-group similarities remain consistently lower, confirming that gradient-derived groups reflect stable cross-sample update patterns rather than artifacts of a specific calibration subset.

On the output side, we rank output channels by their input--output dependency energy and track the cumulative energy as a function of the retained fraction. As shown in Fig.~\ref{fig:motivation}(b), the cumulative curve rises steeply above the uniform baseline and approaches saturation once approximately 30\% of the output channels are retained, with additional channels providing only marginal gains. These findings affirmatively answer both questions and reveal a clear structural asymmetry: input-side updates are stably grouped, whereas output-side dependencies are highly concentrated. In essence, related input channels can share the same or adjacent rank slots while output mappings can be selectively sparsified to preserve principal task-relevant interactions, offering a direct structural remedy to the uniform redundancy of standard LoRA.

Motivated by these observations, we propose Channel-Structured Interaction LoRA (CS-LoRA), which reorganizes low-rank adaptation through structured input aggregation and selective output mapping. On the input side, CS-LoRA uses a small calibration set to extract task-gradient signatures and constructs a fixed structured \(A\) according to gradient similarity, allowing channels with similar update patterns to share rank slots. Because a single input channel may participate in multiple task-update patterns, CS-LoRA further introduces overlapping channel assignment, through which each channel can connect to multiple rank slots with normalized weights. Row-energy normalization is then applied to balance the activation scales of the resulting slots and prevent individual rank slots from dominating the aggregated representation. On the output side, CS-LoRA estimates the importance of individual output-mapping parameters and constructs a selective \(B\) by retaining high-importance entries and removing entries with lower contributions. Together, structured \(A\) and selective \(B\) form a two-sided structured adaptation framework. This design jointly exploits task-induced input-channel relationships and non-uniform output importance, thereby improving the utilization of a limited adaptation-parameter budget.

The main contributions of this work are summarized as follows:
\begin{enumerate}
    \item We first revisit LoRA from the complementary perspectives of input-channel organization and output-mapping selection. We then propose Channel-Structured Interaction LoRA (CS-LoRA), the first low-rank adaptation framework to jointly combine structured input aggregation with selective output mapping, thereby reducing redundancy in dense adapters during parameter-efficient downstream task adaptation.

    \item We propose a fixed structured input projection $A$ built from task-gradient signatures, further introducing overlapping channel assignment to associate each input channel with multiple rank slots and applying row-energy normalization to balance activation scales across different slots.

    \item We propose an importance-based selective sparsification mechanism for the output mapping $B$, which retains important output-channel--rank-slot connections and removes entries with lower contributions under a fixed trainable-parameter budget.

    \item Theoretically, CS-LoRA preserves the low-rank update structure for zero-latency weight merging while balancing slot-wise activation scales via row-energy normalization. Empirically, 42 experiments across language understanding, reasoning, and vision benchmarks demonstrate that CS-LoRA reduces trainable parameters by 74.7\%--83.3\% relative to standard LoRA while consistently achieving superior accuracy.
\end{enumerate}
\section{Related Work}\label{sec2}
\subsection{Low-Rank Adaptation Methods}

Parameter-efficient fine-tuning adapts pretrained language models to downstream
tasks by updating only a small subset of parameters or introducing compact
task-specific modules~\citep{pfeiffer2021adapterfusion,mahabadi2021compacter,aghajanyan2021intrinsic,guo2021parameter}. LoRA~\citep{hu2021lora} is a representative approach that
freezes the pretrained weights and expresses each weight update as the product
of two trainable low-rank matrices. Its simple linear parameterization can be
merged into the backbone weights for inference, which has contributed to its
broad adoption. Several methods have subsequently modified how the two
low-rank factors are trained or initialized. LoRA-FA~\citep{zhang2023lorafa}
freezes the input projection $A$ and optimizes only the output matrix $B$,
thereby reducing the activation-memory requirements of adapter training.
PiSSA~\citep{meng2024pissa} initializes the adapter from the principal singular
components of the pretrained weight matrix, whereas
DoRA~\citep{liu2024dora} decomposes a pretrained weight into magnitude and
direction and applies low-rank adaptation to the directional component.

Other methods adjust the allocation or organization of low-rank capacity.
AdaLoRA~\citep{zhang2023adalora} allocates the parameter budget among weight
matrices according to their importance and progressively prunes less important
singular components. HydraLoRA~\citep{tian2024hydralora} adopts an asymmetric
adapter structure to provide more flexible task-specific capacity.
MiSS~\citep{kang2024miss} updates different shards of a pretrained weight using
shared matrices, while Uni-LoRA~\citep{li2025unilora} formulates constrained
LoRA variants through projections from a compact shared parameter space.
GenLoRA~\citep{ouyang2026genlora} further improves parameter efficiency by
generating low-rank basis vectors with lightweight radial basis functions
instead of explicitly storing all basis vectors. These approaches demonstrate
that adaptation efficiency depends not only on the rank, but also on the
organization, generation, and allocation of low-rank parameters.

CS-LoRA differs from these approaches in how it constructs the input-side
factor. Unlike LoRA-FA~\citep{zhang2023lorafa}, which freezes an input projection
primarily to reduce training memory, CS-LoRA derives its fixed structured $A$
from downstream calibration gradients. Unlike MiSS~\citep{kang2024miss} and
Uni-LoRA~\citep{li2025unilora}, which share or reconstruct parameters across
weight shards, layers, or modules, CS-LoRA organizes relationships among input
channels within each adapted linear mapping. Its overlapping assignment further
permits one input channel to participate in multiple rank slots rather than
enforcing a mutually exclusive partition.

\subsection{Parameter Sharing and Sparse Adaptation}

Beyond modifying factor initialization or freezing one matrix, another line of research reduces adapter redundancy through parameter sharing and sparse adaptation. On the sharing side, Compacter~\citep{mahabadi2021compacter} leverages parameterized hypercomplex layers with shared Kronecker factors, while MiSS~\citep{kang2024miss} and Uni-LoRA~\citep{li2025unilora} share or project update parameters across weight shards, layers, or modules to curb storage overhead. On the sparsification side, Diff Pruning~\citep{guo2021parameter} learns sparse task-specific weight differences directly, AdaLoRA~\citep{zhang2023adalora} progressively prunes less informative singular values across layers, and SoRA~\citep{ding2023sora} introduces sparse gates to suppress inactive rank components during training. Together, these methods show that the dense parameterization of standard LoRA~\citep{hu2021lora} is often over-parameterized and that substantial subsets of directions or weights can be removed under comparable parameter budgets.

A closely related body of work studies importance-driven pruning in neural networks, where parameter saliency is estimated from loss sensitivity, gradient--weight products, or training dynamics~\citep{lecun1990optimal,molchanov2017pruning,lee2019snip,sanh2020movement,frankle2019lottery}. In the context of low-rank adaptation, however, most sharing and sparsification methods~\citep{ding2023sora,zhang2023adalora,kang2024miss,li2025unilora} still operate at a coarse structural granularity, acting on entire rank components, weight matrices, layers, or globally shared parameter spaces. Consequently, they do not explicitly determine which correlated input channels within a linear layer should share a low-rank pathway, nor do they distinguish which individual output-channel--rank-slot interactions carry the bulk of task-relevant dependency energy. Fine-grained structural redundancy inside the two low-rank factors therefore remains largely unaddressed.

CS-LoRA bridges these two directions by combining intra-layer input organization with entry-level output sparsification. Unlike SoRA~\citep{ding2023sora} and AdaLoRA~\citep{zhang2023adalora}, which eliminate complete rank components or singular triplets, CS-LoRA tracks EMA-smoothed first-order sensitivity scores for individual entries in $B$ during a short dense warm-up and retains only the highest-contributing output-channel--rank-slot connections under a fixed budget. Rather than applying sharing or pruning solely at the matrix, layer, or rank-component level, CS-LoRA pairs this fine-grained output selection with gradient-guided overlapping input grouping, reducing redundancy on both sides of the adapter while maintaining exact weight merging at inference.
\section{Methodology}

\begin{figure}[pos=htbp]
    \centering
    \includegraphics[width=\textwidth]{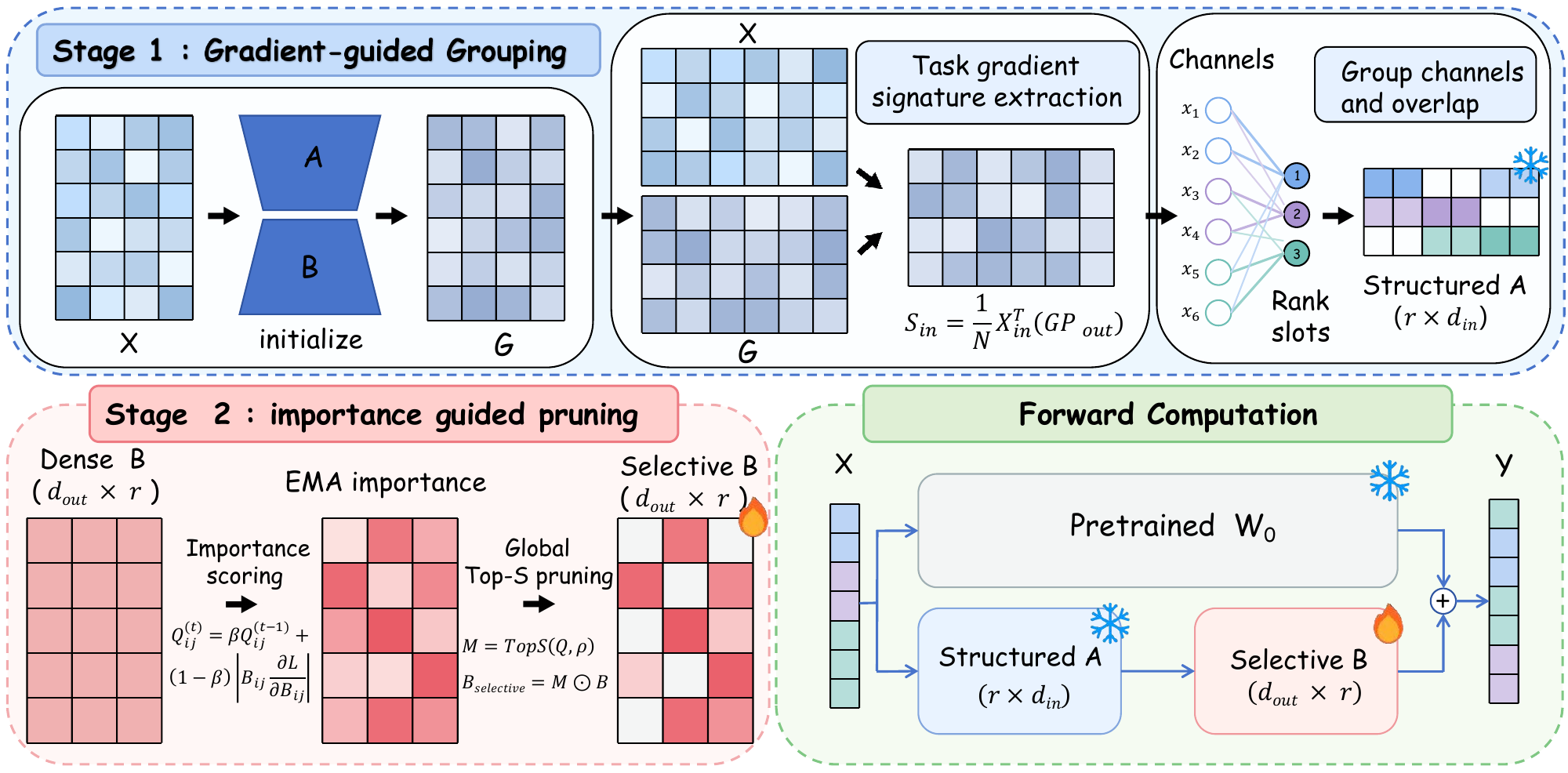}
    \caption{Overview of CS-LoRA. The method first extracts task-gradient
    signatures and groups input channels to construct a structured input matrix.
    It then estimates EMA-based parameter importance and applies global Top-$S$
    pruning to obtain a selective output matrix. During forward propagation,
    the structured input aggregation and selective output mapping are combined
    to produce the adapted representation.}
    \label{fig:method_overview}
\end{figure}

In this section, we introduce Channel-Structured Interaction LoRA
(CS-LoRA), a structured low-rank adaptation framework illustrated in
Fig.~\ref{fig:method_overview}. CS-LoRA derives task-gradient signatures
from a small calibration set to construct a structured input matrix
$A_{\mathrm{str}}$ and applies selective sparsification to the output
matrix $B$. By combining fixed input aggregation with trainable and
selectively retained output interactions, CS-LoRA seeks to use a
constrained parameter budget more effectively.

\subsection{Channel-Structured Input Matrix}

Let $W_0\in\mathbb{R}^{d_{\mathrm{out}}\times d_{\mathrm{in}}}$ be a
frozen pretrained weight matrix and let $x\in\mathbb{R}^{d_{\mathrm{in}}}$.
Standard LoRA parameterizes the residual update as

\begin{equation}
    \Delta W=BA
    =\sum_{k=1}^{r}\boldsymbol b_k\boldsymbol a_k^{\top},
    \qquad
    A\in\mathbb{R}^{r\times d_{\mathrm{in}}},\quad
    B\in\mathbb{R}^{d_{\mathrm{out}}\times r},
    \label{eq:standard_lora}
\end{equation}
so that $y=(W_0+\Delta W)x=W_0x+B(Ax)$.  The rank satisfies
$\operatorname{rank}(\Delta W)\leq r$, but both factors are dense and
trainable.  CS-LoRA replaces $A$ with a fixed, task-conditioned sparse
operator while retaining a trainable output factor.

For a calibration set of $N$ samples, let
$x_n\in\mathbb{R}^{d_{\mathrm{in}}}$ be the layer input and
$g_n=\partial\ell_n/\partial y_n\in\mathbb{R}^{d_{\mathrm{out}}}$ the
gradient at its output.  The per-sample gradient of the dense weight is

\begin{equation}
    \nabla_W\ell_n=g_nx_n^{\top},
    \qquad
    \frac{\partial\ell_n}{\partial W_{:,i}}=x_{ni}g_n.
    \label{eq:outer_product_gradient}
\end{equation}

Thus, the update behavior of input channel $i$ is represented by the
calibration average of its column-gradient vectors.  To avoid storing a
$d_{\mathrm{out}}$-dimensional signature, we use a fixed projection~\citep{johnson1984extensions,achlioptas2003database}
$P_{\mathrm{out}}\in\mathbb{R}^{d_{\mathrm{out}}\times q}$ and define

\begin{align}
    s_i
    &=\frac{1}{N}\sum_{n=1}^{N}x_{ni}P_{\mathrm{out}}^{\top}g_n
      \in\mathbb{R}^{q},
      \label{eq:channel_signature}\\
    S_{\mathrm{in}}
    &=\frac{1}{N}X^{\top}GP_{\mathrm{out}}
      \in\mathbb{R}^{d_{\mathrm{in}}\times q},
      \label{eq:input_signatures}
\end{align}
where the $n$th rows of
$X\in\mathbb{R}^{N\times d_{\mathrm{in}}}$ and
$G\in\mathbb{R}^{N\times d_{\mathrm{out}}}$ are $x_n^{\top}$ and
$g_n^{\top}$, respectively.  Equations~\eqref{eq:outer_product_gradient}
and~\eqref{eq:channel_signature} show that the signature serves as a compressed empirical estimate of
the task-loss gradient associated with a column of $W$.

We stabilize the signature scale before direction-oriented grouping,

\begin{equation}
    \bar s_i=\frac{s_i}{\lVert s_i\rVert_2+\varepsilon_s},
    \qquad \varepsilon_s>0,
    \label{eq:signature_normalization}
\end{equation}
and obtain $r$ unit-norm prototypes by a spherical clustering objective~\citep{dhillon2001concept}:

\begin{equation}
    \min_{c,\{\mu_k\}_{k=1}^{r}}
    \sum_{i=1}^{d_{\mathrm{in}}}
    \lVert\bar s_i-\mu_{c_i}\rVert_2^2
    \quad\text{s.t.}\quad
    c_i\in\{1,\ldots,r\},\ \lVert\mu_k\rVert_2=1.
    \label{eq:spherical_clustering}
\end{equation}
The prototypes define the rank slots of the fixed structured matrix
$A_{\mathrm{str}}\in\mathbb{R}^{r\times d_{\mathrm{in}}}$.

\subsection{Overlapping Channel Assignment}

Hard clustering restricts every channel to a single rank slot.  We instead
derive overlapping assignment from a cardinality-constrained,
entropy-regularized problem.  Let
$d_{ik}=d(\bar s_i,\mu_k)$ and let
$\Delta^r=\{w\in\mathbb{R}_{+}^{r}:\mathbf 1^{\top}w=1\}$ be the
probability simplex.  For every input channel $i$, define

\begin{equation}
\begin{aligned}
w_i^{\star}
\in
\underset{\substack{w\in\Delta^{r}\\ \lVert w\rVert_{0}\leq K}}
{\arg\min}
\left\{
\sum_{k=1}^{r} w_k d_{ik}
+
\tau \sum_{k=1}^{r} w_k \log w_k
\right\},
\qquad \tau>0,
\end{aligned}
\label{eq:entropy_assignment_problem}
\end{equation}
with the convention $0\log0=0$.  For any fixed support, the
Karush--Kuhn--Tucker conditions~\citep{boyd2004convex} give a Gibbs distribution.  Comparing the
optimal values over supports shows that an optimal support is formed by the
$K$ smallest distances (up to ties).  Hence, with
$\mathcal N_K(i)=\operatorname{TopK}_k(-d_{ik})$, the solution is

\begin{equation}
    w_{ik}^{\star}=
    \begin{cases}
    \displaystyle
    \frac{\exp(-d_{ik}/\tau)}
    {\sum_{j\in\mathcal N_K(i)}\exp(-d_{ij}/\tau)},
    & k\in\mathcal N_K(i),\\[8pt]
    0, & k\notin\mathcal N_K(i).
    \end{cases}
    \label{eq:assignment_weight}
\end{equation}
We set $A_{\mathrm{str}}[k,i]=w_{ik}^{\star}$.  Therefore,

\begin{equation}
    A_{\mathrm{str}}\geq0,\qquad
    \mathbf 1_r^{\top}A_{\mathrm{str}}=\mathbf 1_{d_{\mathrm{in}}}^{\top},
    \qquad
    \operatorname{nnz}(A_{\mathrm{str}})\leq Kd_{\mathrm{in}}.
    \label{eq:assignment_constraints}
\end{equation}
The construction reduces exactly to hard assignment when $K=1$.
For $K>1$, it is a sparse convex combination over locally compatible
rank slots rather than an unconstrained dense projection.

\subsection{Row-Energy Normalization}

Overlapping groups can have unequal activation scale even when their columns
sum to one.  Let the empirical second-moment matrix of the calibration inputs
be

\begin{equation}
    C_x=\frac{1}{N}X^{\top}X\geq0.
    \label{eq:input_second_moment}
\end{equation}
Writing $a_k^{\top}=A_{\mathrm{str}}[k,:]$ and
$z=A_{\mathrm{str}}x$, the energy of slot $k$ is exactly

\begin{equation}
    E_k=\mathbb E_{\mathrm{cal}}[z_k^2]
       =a_k^{\top}C_xa_k\geq0.
    \label{eq:row_energy}
\end{equation}
Define

\begin{equation}
    D_E=\operatorname{diag}(E_1+\epsilon,\ldots,E_r+\epsilon),
    \qquad
    \widetilde A_{\mathrm{str}}=D_E^{-1/2}A_{\mathrm{str}},
    \qquad \epsilon>0.
    \label{eq:normalized_a}
\end{equation}
The $k$th normalized slot then satisfies

\begin{equation}
    \mathbb E_{\mathrm{cal}}
    \big[(\widetilde a_k^{\top}x)^2\big]
    =\frac{E_k}{E_k+\epsilon}\leq1.
    \label{eq:per_slot_energy}
\end{equation}
This operation preserves the support of $A_{\mathrm{str}}$ and changes only
its row scale.  

\subsection{Selective Output Matrix}

Let $B^{(t)}\in\mathbb{R}^{d_{\mathrm{out}}\times r}$ denote the output
factor at optimization step $t$.  The instantaneous first-order sensitivity
of interaction $(j,k)$ is

\begin{equation}
    q_{jk}^{(t)}=
    \left|B_{jk}^{(t)}
    \frac{\partial\mathcal L_t}{\partial B_{jk}^{(t)}}\right|.
    \label{eq:instantaneous_importance}
\end{equation}
To reduce the variance of a score computed from a single minibatch, CS-LoRA
uses the exponential moving average~\citep{polyak1992acceleration}

\begin{equation}
    Q_{jk}^{(t)}=\beta Q_{jk}^{(t-1)}
    +(1-\beta)q_{jk}^{(t)},
    \qquad 0\leq\beta<1.
    \label{eq:ema_importance}
\end{equation}
At the pruning step, a target density $\rho\in(0,1]$ determines the integer
budget $S=\lfloor\rho r d_{\mathrm{out}}\rfloor$.  The binary mask is the
solution of the fixed-budget combinatorial problem

\begin{equation}
M_B^{\star}
\in
\underset{\substack{
M\in\{0,1\}^{d_{\mathrm{out}}\times r}\\
\lVert M\rVert_{0}=S
}}{\arg\max}
\left\langle M,Q^{(t)}\right\rangle_{F},
\qquad
S=\left\lfloor \rho\,r\,d_{\mathrm{out}}\right\rfloor .
\label{eq:mask_optimization}
\end{equation}
Because the objective is separable and all entries have equal unit cost, an
exact optimizer is obtained by retaining the global Top-$S$ entries of
$Q^{(t)}$ (with arbitrary deterministic tie breaking).  The selective factor
and the CS-LoRA update are

\begin{equation}
    \widetilde B=M_B^{\star}\odot B,
    \qquad
    \Delta W=\widetilde B\widetilde A_{\mathrm{str}}
    \in\mathbb{R}^{d_{\mathrm{out}}\times d_{\mathrm{in}}}.
    \label{eq:cslora_update}
\end{equation}

\subsection{Training and Inference}

CS-LoRA operates through a three-stage workflow consisting of
calibration-driven structure construction, dense warm-up with selective
pruning, and post-pruning sparse fine-tuning.

\subsubsection{Initialization and calibration stage}
Prior to downstream fine-tuning, a single calibration pass over a small representative subset \(\mathcal{D}_{\mathrm{cal}}\) collects the layer inputs \(X\) and output gradients \(G\). These quantities are used to compute the task-gradient signatures, perform spherical grouping and Top-\(K\) overlapping assignment, and construct the normalized input factor \(\widetilde{A}_{\mathrm{str}}\) via Eqs.~\eqref{eq:input_signatures}--\eqref{eq:normalized_a}. Thus, \(\widetilde{A}_{\mathrm{str}}\) is initialized from calibration gradients rather than randomly, and is frozen together with the pretrained backbone weight \(W_0\) throughout downstream fine-tuning. No parameter gradients or optimizer states are maintained for
the fixed input factor during subsequent training.
Gradients may still propagate through this factor to trainable
components in preceding layers. On the output side, we initialize the trainable matrix $B^{(0)}$ with small zero-mean Gaussian entries, $B_{jk}^{(0)} \sim \mathcal{N}(0, (10^{-3})^2)$, while setting the EMA importance accumulator $Q^{(0)} = \mathbf{0}$ and the binary mask $M_B$ to an all-ones matrix. Rather than enforcing exact zero initialization, this small-scale perturbation keeps the initial update $\Delta W^{(0)} = B^{(0)}\widetilde{A}_{\mathrm{str}}$ close to zero while providing non-degenerate first-order sensitivity signals from the onset of dense warm-up, during which all entries of $B$ are updated and scored prior to pruning.

\subsubsection{Dense warm-up and selective pruning stage}
During the initial $T_{\mathrm{warm}}$ optimization steps, the output factor
$B$ is updated densely so that every output-channel--rank-slot interaction can
adapt to the downstream objective and accumulate reliable sensitivity
statistics. At each warm-up step $t$, CS-LoRA computes the instantaneous
first-order Taylor importance $q_{jk}^{(t)}$ in
Eq.~\eqref{eq:instantaneous_importance}~\citep{lecun1990optimal,molchanov2017pruning,lee2019snip,sanh2020movement,frankle2019lottery} and updates the smoothed score
$Q_{jk}^{(t)}$ via Eq.~\eqref{eq:ema_importance}. At step $t = T_{\mathrm{warm}}$,
the global Top-$S$ selection problem in Eq.~\eqref{eq:mask_optimization} is
solved once to fix the binary mask $M_B^\star$ under the target retention
budget $S = \lfloor \rho r d_{\mathrm{out}} \rfloor$ for the remainder of downstream fine-tuning.

\subsubsection{Post-pruning fine-tuning and inference}

Once $M_B^\star$ is fixed, fine-tuning proceeds with $B$ maintained as a masked dense tensor: only retained connections participate in the forward pass, and gradients at pruned positions are masked to zero. Over training data $\mathcal{D}$, this stage optimizes
\begin{equation}
    \min_B\;
    \frac{1}{|\mathcal{D}|}
    \sum_{(x,y)\in\mathcal{D}}
    \ell\!\left(
        f_{\theta_0,\,
        M_B^\star\odot B,\,
        \widetilde{A}_{\mathrm{str}}}(x),
        y
    \right).
    \label{eq:training_objective}
\end{equation}

At inference, CS-LoRA supports two deployment modes. For compact multi-task serving, the pruned output factor is exported as a lightweight tuple of retained values and flattened indices; the unmerged projection gathers the corresponding features and accumulates their weighted contributions into the output channels via direct indexed operations rather than CSR/COO sparse kernels. Alternatively, the learned update $\Delta W = (M_B^\star\odot B)\widetilde{A}_{\mathrm{str}}$ can be merged directly into the pretrained weight $W_0$, eliminating all adapter overhead during inference.

\subsection{Theoretical and Parameter Analysis}

We now formalize the algebraic, statistical, and computational properties of
CS-LoRA. These results establish that structured input aggregation and
selective output masking preserve the low-rank update form, bound the
calibration-stage adapter energy, and minimize a first-order pruning surrogate.

\begin{proposition}[Rank Preservation under Normalization and Masking]
\label{prop:rank}
Let $\widetilde A_{\mathrm{str}} = D_E^{-1/2} A_{\mathrm{str}}$ with $\epsilon > 0$
and let $\widetilde B = M_B^\star \odot B$ be the selectively masked output
factor. The CS-LoRA weight update $\Delta W = \widetilde B \widetilde A_{\mathrm{str}}$
satisfies
\begin{equation}
    \operatorname{rank}(\Delta W)
    \leq
    \min\!\left\{
      \operatorname{rank}(M_B^{\star}\odot B),
      \operatorname{rank}(A_{\mathrm{str}})
    \right\}
    \leq r.
    \label{eq:rank_bound}
\end{equation}
\end{proposition}
\begin{proof}
\renewcommand{\qedsymbol}{}
By Sylvester's rank inequality for matrix products,

\begin{equation}
\operatorname{rank}(\widetilde B \widetilde A_{\mathrm{str}}) \le \min\{\operatorname{rank}(\widetilde B), \operatorname{rank}(\widetilde A_{\mathrm{str}})\}.
\end{equation}

Because $E_k \ge 0$ and $\epsilon > 0$, the diagonal matrix
$D_E = \operatorname{diag}(E_1+\epsilon,\ldots,E_r+\epsilon)$ is strictly
positive definite and hence invertible. Left-multiplication by an invertible
matrix preserves rank, so

\begin{equation}
\operatorname{rank}(\widetilde A_{\mathrm{str}}) = \operatorname{rank}(A_{\mathrm{str}}) \le r.
\end{equation}

Combining this with $\operatorname{rank}(\widetilde B) \le r$ yields
Eq.~\eqref{eq:rank_bound}.
\end{proof}

Proposition~\ref{prop:rank} confirms that row-energy normalization does not
alter the rank of the input projection, whereas output masking may reduce the
effective rank of $\widetilde B$ without ever exceeding the nominal rank $r$.

\begin{proposition}[Calibration-Distribution Energy Control]
\label{prop:energy}
Let $\widetilde z = \widetilde A_{\mathrm{str}} x$ denote the aggregated
representation. Over the calibration distribution, the expected
squared norm of the adapter residual $\Delta W x$ satisfies
\begin{equation}
    \mathbb E_{\mathrm{cal}}\!\left[\lVert\Delta W x\rVert_2^2\right]
    \leq
    \lVert M_B^{\star}\odot B\rVert_2^2
    \sum_{k=1}^{r}\frac{E_k}{E_k+\epsilon}
    \leq
    r\lVert M_B^{\star}\odot B\rVert_2^2.
    \label{eq:adapter_energy_bound}
\end{equation}
\end{proposition}
\begin{proof}
\renewcommand{\qedsymbol}{}
Summing the per-slot identity in Eq.~\eqref{eq:per_slot_energy} across all
$r$ slots gives

\begin{equation}
\mathbb E_{\mathrm{cal}}[\lVert \widetilde z \rVert_2^2] = \sum_{k=1}^r E_k/(E_k+\epsilon) \le r.
\end{equation}

By submultiplicativity of the spectral norm,

\begin{equation}
\lVert \Delta W x \rVert_2^2 = \lVert \widetilde B \widetilde z \rVert_2^2 \le \lVert \widetilde B \rVert_2^2 \lVert \widetilde z \rVert_2^2.
\end{equation}

Taking expectations over the calibration set directly yields
Eq.~\eqref{eq:adapter_energy_bound}.
\end{proof}

Beyond bounding activation energy (Proposition~\ref{prop:energy}), we analyze how row-energy normalization governs the spectral conditioning of aggregated features and the gradient scale of the output factor $B$.

\begin{proposition}[Feature Conditioning under Row-Energy Normalization]
\label{prop:slot_conditioning}
Let $C_x = \mathbb{E}_{\mathrm{cal}}[xx^\top]$ and $E_k = a_k^\top C_x a_k > 0$, where $a_k^\top$ is the $k$th row of $A_{\mathrm{str}}$. Define the normalized slot-correlation matrix $R_{k\ell} = a_k^\top C_x a_\ell / \sqrt{E_k E_\ell}$, with maximum off-diagonal coherence $\mu = \max_{k \neq \ell} |R_{k\ell}|$ for $r \ge 2$, and set $\alpha_k = E_k / (E_k + \epsilon)$ with $\alpha_{\min} = \min_k \alpha_k$ and $\alpha_{\max} = \max_k \alpha_k$. Whenever $(r-1)\mu < 1$, the aggregated feature second-moment matrix $H = \mathbb{E}_{\mathrm{cal}}[\widetilde{z}\widetilde{z}^\top]$ ($\widetilde{z} = \widetilde{A}_{\mathrm{str}} x$) is positive definite and satisfies
\begin{align}
    \lambda_{\min}(H) &\geq \alpha_{\min}\bigl(1-(r-1)\mu\bigr), \label{eq:slot_lambda_min}\\
    \lambda_{\max}(H) &\leq \alpha_{\max}\bigl(1+(r-1)\mu\bigr), \label{eq:slot_lambda_max}
\end{align}
yielding the condition-number bound
\begin{equation}
    \kappa_2(H)
    \leq
    \frac{\alpha_{\max}}{\alpha_{\min}}
    \frac{1+(r-1)\mu}{1-(r-1)\mu}.
    \label{eq:slot_condition_number}
\end{equation}
In particular, if $E_k \ge E_{\min} > 0$ for all $k$, then $\alpha_{\max}/\alpha_{\min} \le 1 + \epsilon/E_{\min}$.
\end{proposition}

\begin{proof}
\renewcommand{\qedsymbol}{}
Since $R$ has unit diagonal, applying Cauchy--Schwarz gives, for any $v \in \mathbb{R}^r$,
\begin{equation}
    |v^\top (R - I) v|
    \leq \mu \sum_{k \neq \ell} |v_k||v_\ell|
    \leq (r-1)\mu \|v\|_2^2,
\end{equation}
where the last step uses $(\sum_k |v_k|)^2 \le r \sum_k v_k^2$. Setting $h = (r-1)\mu$ yields $(1-h)I \le R \le (1+h)I$. With $D_\alpha = \operatorname{diag}(\sqrt{\alpha_1},\ldots,\sqrt{\alpha_r})$, we have $H = D_\alpha R D_\alpha$ by construction, and hence $(1-h)D_\alpha^2 \le H \le (1+h)D_\alpha^2$. Eqs.~\eqref{eq:slot_lambda_min}--\eqref{eq:slot_condition_number} follow directly from the Rayleigh quotient. Finally, $\alpha_{\max} \le 1$ and $\alpha_{\min} \ge E_{\min}/(E_{\min}+\epsilon)$ yield $\alpha_{\max}/\alpha_{\min} \le 1 + \epsilon/E_{\min}$.
\end{proof}

Proposition~\ref{prop:slot_conditioning} decouples feature conditioning into slot-scale imbalance ($\alpha_{\max}/\alpha_{\min}$) and inter-slot coherence ($\mu$). Row-energy normalization compresses the scale ratio toward $1$ whenever $\epsilon \ll E_{\min}$, while gradient-guided grouping partitions distinct update patterns across slots to keep inter-slot coherence low.

\begin{proposition}[Output-Factor Gradient Bound]
\label{prop:output_gradient_bound}
At a given parameter state, consider $y = y_0 + c(M \odot B)\widetilde{A}_{\mathrm{str}}x$, where $M$ is a fixed binary mask, $c$ is the adapter scaling factor, and $y_0$ is independent of $B$. Let $\delta = \partial\ell / \partial y$. If $\|\delta\|_2 \le G_{\max}$ almost surely and the input second-moment matrix satisfies $C_t = \mathbb{E}_t[xx^\top] \le \gamma C_x$ for finite $G_{\max}, \gamma \ge 0$, then
\begin{equation}
    \mathbb{E}_t\!\left[\|\nabla_B \ell\|_F^2\right]
    \leq
    c^2 G_{\max}^2 \gamma \sum_{k=1}^{r} \frac{E_k}{E_k + \epsilon}
    \leq
    c^2 G_{\max}^2 \gamma r,
    \label{eq:output_gradient_bound}
\end{equation}
with $\gamma = 1$ on the calibration distribution.
\end{proposition}

\begin{proof}
\renewcommand{\qedsymbol}{}
Writing $\widetilde{z} = \widetilde{A}_{\mathrm{str}}x$, the chain rule gives $\nabla_B \ell = c M \odot (\delta \widetilde{z}^\top)$. Since binary masking cannot increase the Frobenius norm,
\begin{equation}
    \|\nabla_B \ell\|_F^2
    \leq c^2 \|\delta \widetilde{z}^\top\|_F^2
    = c^2 \|\delta\|_2^2 \|\widetilde{z}\|_2^2
    \leq c^2 G_{\max}^2 \|\widetilde{z}\|_2^2.
\end{equation}
Taking expectations yields
\begin{equation}
    \mathbb{E}_t[\|\widetilde{z}\|_2^2]
    = \operatorname{tr}(\widetilde{A}_{\mathrm{str}} C_t \widetilde{A}_{\mathrm{str}}^\top)
    \leq \gamma \operatorname{tr}(\widetilde{A}_{\mathrm{str}} C_x \widetilde{A}_{\mathrm{str}}^\top)
    = \gamma \sum_{k=1}^{r} \frac{E_k}{E_k + \epsilon},
\end{equation}
which combines with the norm bound above to establish Eq.~\eqref{eq:output_gradient_bound}.
\end{proof}

Without row-energy normalization, the gradient norm bound scales with the raw slot energy $\sum_{k=1}^{r} E_k$, allowing heavily populated input groups to dominate the updates of $B$. Normalization replaces this factor with $\sum_{k=1}^{r} E_k / (E_k + \epsilon) \le r$, directly preventing gradient amplification from group-size imbalance, while $\gamma$ absorbs shifts in $C_t$ induced by upstream updates or dropout during fine-tuning.

\begin{proposition}[First-Order Local Pruning Surrogate]
\label{prop:pruning}
At pruning step $t$, let $\mathcal P$ denote the set of removed entries in
$B^{(t)}$ and define the perturbation $\delta B_{jk} = -B_{jk}^{(t)}$ for
$(j,k)\in\mathcal P$ and $0$ otherwise. If $\mathcal L_t$ is twice
continuously differentiable with Hessian spectral norm bounded by $L_B$ along
the segment between $B^{(t)}$ and $B^{(t)}+\delta B$, then
\begin{equation}
    \left|\mathcal L_t(B^{(t)}+\delta B)-\mathcal L_t(B^{(t)})\right|
    \leq
    \sum_{(j,k)\in\mathcal P} q_{jk}^{(t)}
    + \frac{L_B}{2}\lVert\delta B\rVert_F^2.
    \label{eq:taylor_pruning_bound}
\end{equation}
\end{proposition}
\begin{proof}
\renewcommand{\qedsymbol}{}
Applying Taylor's theorem with Lagrange remainder gives

\begin{equation}
\mathcal L_t(B^{(t)}+\delta B) - \mathcal L_t(B^{(t)}) = \langle \nabla_B \mathcal L_t, \delta B \rangle + R_2,
\end{equation}

where $|R_2| \le \frac{L_B}{2}\lVert \delta B \rVert_F^2$. By the triangle
inequality and the definition of $q_{jk}^{(t)}$ in
Eq.~\eqref{eq:instantaneous_importance},

\begin{equation}
|\langle \nabla_B \mathcal L_t, \delta B \rangle| = \left|\sum_{(j,k)\in\mathcal P} \frac{\partial \mathcal L_t}{\partial B_{jk}^{(t)}}(-B_{jk}^{(t)})\right| \le \sum_{(j,k)\in\mathcal P} q_{jk}^{(t)},
\end{equation}

completing the proof.
\end{proof}

The EMA accumulator $Q^{(t)}$ in Eq.~\eqref{eq:ema_importance} provides a
variance-reduced temporal estimate of $q_{jk}^{(t)}$. Solving
Eq.~\eqref{eq:mask_optimization} via global Top-$S$ selection therefore
minimizes the omitted mass of this separable first-order surrogate under the
exact cardinality budget $S$.

\subsubsection{Parameter and operation counts}
For one adapted linear layer, dense LoRA has

\begin{equation}
    N_{\mathrm{LoRA}}
    =
    r\left(d_{\mathrm{in}}+d_{\mathrm{out}}\right).
    \label{eq:lora_parameters}
\end{equation}
After pruning, exactly $S$ output connections remain active. We report this effective post-pruning parameter count as

\begin{equation}
    N_{\mathrm{CS\text{-}LoRA}}
    =S=\lfloor\rho r d_{\mathrm{out}}\rfloor,
    \label{eq:cslora_parameters}
\end{equation}
and its exact post-pruning trainable-parameter ratio is

\begin{equation}
    \eta_{\mathrm{param}}
    =
    \frac{N_{\mathrm{CS\text{-}LoRA}}}{N_{\mathrm{LoRA}}}
    =
    \frac{\lfloor\rho r d_{\mathrm{out}}\rfloor}
         {r(d_{\mathrm{in}}+d_{\mathrm{out}})}
    \leq
    \frac{\rho d_{\mathrm{out}}}
         {d_{\mathrm{in}}+d_{\mathrm{out}}}.
    \label{eq:parameter_ratio}
\end{equation}
The fixed input structure additionally stores at most $Kd_{\mathrm{in}}$
nonzero values and their indices, but these are not trainable parameters.
While dense warm-up optimizes all $r d_{\mathrm{out}}$ entries and masked fine-tuning keeps the dense parameter tensor (along with its optimizer states) allocated in memory, only the $S$ selected connections remain active after pruning and are exported with their indices during compact conversion. Accordingly, Eq.~\eqref{eq:cslora_parameters} characterizes the active post-pruning parameter count and the number of stored output values, distinct from training-time memory allocation.

Using sparse matrix--vector products and ignoring index-management overhead,
the adapter forward pass requires at most

\begin{equation}
    C_{\mathrm{CS\text{-}LoRA}}
    =
    \mathcal O\!\left(Kd_{\mathrm{in}}+S\right)
    =\mathcal O\!\left(Kd_{\mathrm{in}}+
    \rho r d_{\mathrm{out}}\right)
    \label{eq:sparse_compute}
\end{equation}
multiply--accumulate operations per token, compared with
$\mathcal{O}(r(d_{\mathrm{in}}+d_{\mathrm{out}}))$ for dense LoRA.

To make the parameter and computation differences explicit, we compare
standard LoRA, LoRA-FA, and CS-LoRA for one adapted linear layer. Table~\ref{tab:theoretical_comparison}
summarizes the trainable parameter count, the number of nonzero adapter
connections used in the forward pass, and the resulting rank bound. Here,
``active connections'' denotes nonzero adapter connections involved in the
factorized low-rank computation, rather than entries of the dense pretrained
weight matrix.
\begin{table}[pos=htbp]
\centering
\caption{Theoretical comparison for one adapted linear layer. ''Active
connections'' counts nonzero adapter connections used in the forward pass.}
\label{tab:theoretical_comparison}

\setlength{\tabcolsep}{6pt}
\renewcommand{\arraystretch}{1.15}

\begin{tabularx}{\textwidth}{@{}
    >{\raggedright\arraybackslash}p{0.16\textwidth}
    >{\centering\arraybackslash}X
    >{\centering\arraybackslash}X
    >{\centering\arraybackslash}p{0.14\textwidth}
@{}}
\toprule
Method
& Trainable parameters
& Active connections
& Rank bound \\
\midrule
LoRA
& $r(d_{\mathrm{in}}+d_{\mathrm{out}})$
& $r(d_{\mathrm{in}}+d_{\mathrm{out}})$
& $r$ \\

LoRA-FA
& $r d_{\mathrm{out}}$
& $r(d_{\mathrm{in}}+d_{\mathrm{out}})$
& $r$ \\

CS-LoRA
& $\left\lfloor \rho r d_{\mathrm{out}}\right\rfloor$
& $K d_{\mathrm{in}}
 + \left\lfloor \rho r d_{\mathrm{out}}\right\rfloor$
& $r$ \\
\bottomrule
\end{tabularx}
\end{table}
For standard LoRA, both low-rank factors are dense and trainable, resulting in
$r(d_{\mathrm{in}}+d_{\mathrm{out}})$ trainable parameters and the same number
of active factorized connections. LoRA-FA freezes the input factor and therefore
optimizes only the output factor, reducing the number of trainable parameters to
$r d_{\mathrm{out}}$, while retaining the same dense factorized connectivity
during the forward pass. In contrast, CS-LoRA fixes the structured input factor
with at most $K d_{\mathrm{in}}$ nonzero connections and retains only a fraction
$\rho$ of the output connections. Its trainable parameter count is therefore
$\left\lfloor \rho r d_{\mathrm{out}}\right\rfloor$, while its total number of
active adapter connections is
$K d_{\mathrm{in}}+\left\lfloor \rho r d_{\mathrm{out}}\right\rfloor$.
All three methods preserve the same rank bound
$\operatorname{rank}(\Delta W)\leq r$; the efficiency of CS-LoRA comes from
reducing the input-side support and output-side connectivity without changing
this rank bound.
Together they separate the roles of
$r$, which limits update rank; $K$, which limits input-side support; and
$\rho$, which fixes the output-side trainable budget, for fair resource comparisons.

\subsection{Zero-Latency Inference and Structural Compatibility}
\label{sec:compatibility}

\subsubsection{Zero-latency weight merging}
Because CS-LoRA applies structural grouping and selective masking strictly to
the linear factor matrices rather than introducing activation-space
nonlinearities, the learned update remains an exact linear operator
$\Delta W = (M_B^\star \odot B)\widetilde A_{\mathrm{str}}$. Once training
concludes, $\Delta W$ can be merged algebraically into the frozen backbone
weight as $W_{\mathrm{merged}} = W_0 + \Delta W$. Deployment therefore incurs
zero additional inference latency or architectural modification relative to
the pretrained model, while multi-task serving can alternatively store only
the compact sparse pair $(\widetilde B, \widetilde A_{\mathrm{str}})$ on disk.

\subsubsection{Compatibility with advanced LoRA variants}
Because CS-LoRA preserves the standard factorized update form, it is
structurally compatible with orthogonal PEFT enhancements. For example, in
magnitude--direction decomposition frameworks such as DoRA~\citep{liu2024dora},
the directional update can be directly parameterized by CS-LoRA as
$W' = m \odot \frac{W_0 + \widetilde B \widetilde A_{\mathrm{str}}}{\lVert W_0 + \widetilde B \widetilde A_{\mathrm{str}}\rVert_c}$,
where $m$ is a learnable column-wise magnitude vector. Similarly, because
$\widetilde A_{\mathrm{str}}$ is fixed after calibration and requires no
optimizer states, CS-LoRA can be paired with quantized backbones such as
QLoRA~\citep{dettmers2023qlora} to further reduce training memory footprint without altering its update structure.
\section{Experiments}
\label{sec:experiments}

We evaluate CS-LoRA on natural language understanding, mathematical reasoning,
commonsense reasoning, and image classification. Specifically, we use
RoBERTa-base and RoBERTa-large~\citep{liu2019roberta} for natural language
understanding, LLaMA 3-8B~\citep{dubey2024llama3} for mathematical and
commonsense reasoning, and ViT-base and ViT-large~\citep{dosovitskiy2021image}
for image classification.

\subsection{Experimental Settings}
\label{sec:exp_settings}

All experiments are conducted on NVIDIA A100 GPUs using the AdamW optimizer with a learning rate of $10^{-4}$, an effective batch size of 16, and a default adapter rank of $r = 8$. Across all benchmarks, CS-LoRA uses Top-2 overlapping input-channel assignment, an output retention density of $\rho = 0.5$, and an EMA decay factor of $\beta = 0.9$. For GLUE (RoBERTa-base and RoBERTa-large), we use a linear learning-rate schedule with a warmup ratio of 0.06, a weight decay of 0.01, LoRA scaling $\alpha = 16$, and an adapter dropout of 0, applying the same learning rate ($10^{-4}$) to both the adapter parameters and the classification head; dense warm-up runs for 150 optimizer steps before fixing the pruning mask. For mathematical and commonsense reasoning (LLaMA3-8B), the pretrained backbone is loaded in 4-bit NF4 quantization and fine-tuned with a per-device micro-batch size of 2 (accumulated to an effective batch size of 16), an adapter dropout of 0, and 150 dense warm-up steps prior to pruning. Unless otherwise noted, all ablation and analysis experiments follow this mathematical reasoning setup, varying only the factor under study.

\subsubsection{Benchmarks and backbones}
\begin{itemize}
    \item \textbf{Natural Language Understanding (GLUE):} We fine-tune
    RoBERTa-base and RoBERTa-large on six standard GLUE tasks: CoLA, MRPC,
    QNLI, RTE, SST-2, and STS-B, reporting Matthews correlation for CoLA,
    Pearson correlation for STS-B, and accuracy for the remaining tasks~\citep{wang2018glue,warstadt2019cola,dolan2005mrpc,rajpurkar2016squad,dagan2006rte,socher2013sst,cer2017semeval}.
    \item \textbf{Visual Classification:} We evaluate encoder-only Vision
    Transformers (ViT-base and ViT-large) across eight image-classification
    benchmarks covering natural, fine-grained, texture, and remote-sensing
    domains: CIFAR-10, CIFAR-100, Describable Textures Dataset (DTD),
    EuroSAT, FGVC-Aircraft, Oxford-IIIT Pet, NWPU-RESISC45, and Stanford Cars~\citep{krizhevsky2009cifar,cimpoi2014dtd,helber2019eurosat,maji2013aircraft,parkhi2012pets,cheng2017resisc45,krause2013cars}.
    \item \textbf{Mathematical Reasoning (Math10K):} Using LLaMA3-8B, we
    fine-tune on the Math10K training corpus and evaluate across six
    arithmetic and algebraic benchmarks: AddSub, MultiArith, SingleEq, SVAMP,
    GSM8K, and AQuA~\citep{hu2023llmadapters,hosseini2014addsub,roy2015multiarith,koncel2015singleeq,patel2021svamp,cobbe2021gsm8k,ling2017aqua}.
    \item \textbf{Commonsense Reasoning (Commonsense170K):} Using LLaMA3-8B,
    we fine-tune on Commonsense170K and evaluate across eight multiple-choice
    and binary reasoning benchmarks: OpenBookQA, ARC-Challenge, WinoGrande,
    PIQA, Social IQa, ARC-Easy, BoolQ, and HellaSwag~\citep{hu2023llmadapters,mihaylov2018openbookqa,clark2018arc,sakaguchi2020winogrande,bisk2020piqa,sap2019socialiqa,clark2019boolq,zellers2019hellaswag}.
\end{itemize}

\subsubsection{Baselines}
We compare CS-LoRA against eight representative PEFT baselines: standard
\textbf{LoRA}~\citep{hu2021lora}; \textbf{LoRA-FA}~\citep{zhang2023lorafa},
which freezes the input projection $A$; \textbf{DoRA}~\citep{liu2024dora},
which decouples weight magnitude and direction; \textbf{PiSSA}~\citep{meng2024pissa},
which initializes adapters from principal singular components;
\textbf{SoRA}~\citep{ding2023sora}, which applies sparse gating over rank
components; \textbf{HydraLoRA}~\citep{tian2024hydralora}, which employs an
asymmetric multi-branch structure; \textbf{MiSS}~\citep{kang2024miss}, which
shares update matrices across weight shards; and \textbf{Uni-LoRA}~\citep{li2025unilora},
which projects from a compact shared parameter space.
\subsection{GLUE Natural Language Understanding Tasks}
\label{sec:glue}

To evaluate the adaptation capability of CS-LoRA on natural language
understanding tasks, we conducted experiments on the GLUE benchmark using
RoBERTa-base and RoBERTa-large. All methods were evaluated under the same
learning rate and training configuration. The results are presented in
Table~\ref{tab:glue_results}.
\begin{table}[pos=htbp]
\centering
\caption{Results on the GLUE benchmark using RoBERTa-base and RoBERTa-large. Task scores are reported as mean $\pm$ standard deviation over three seeds; MRPC uses accuracy and STS-B uses Pearson correlation.}
\label{tab:glue_results}
\renewcommand{\arraystretch}{1.15}
\fontsize{7.8}{9.0}\selectfont
\setlength{\tabcolsep}{1.5pt}
\renewcommand{\scorestd}[2]{\makebox[2.25em][r]{#1}{\fontsize{5.6}{6.5}\selectfont\makebox[2.35em][l]{$\pm$#2}}}
\begin{tabularx}{\textwidth}{@{}c l c *{6}{Y} c@{}}
\toprule
Model & Method & \#Params & CoLA & MRPC & QNLI & RTE & SST2 & STSB & Avg \\
\midrule
& LoRA & 1.33M & \scorestd{60.02}{1.56} & \scorestd{86.05}{0.51} & \scorestd{92.75}{0.11} & \scorestd{76.78}{2.20} & \scorestd{92.72}{0.30} & \scorestd{90.81}{0.16} & 83.19 \\
& SoRA & 1.33M & \scorestd{61.29}{2.73} & \scorestd{86.68}{0.37} & \scorestd{92.37}{0.07} & \scorestd{78.34}{2.01} & \scorestd{89.19}{1.11} & \scorestd{89.06}{0.44} & 82.82 \\
& LoRA-FA & 0.66M & \scorestd{59.41}{1.17} & \scorestd{88.07}{0.28} & \scorestd{92.32}{0.17} & \scorestd{73.29}{2.73} & \scorestd{94.23}{0.43} & \scorestd{89.79}{0.12} & 82.85 \\
& DoRA & 1.41M & \scorestd{59.07}{1.94} & \scorestd{89.30}{0.86} & \scorestd{90.80}{0.05} & \scorestd{73.70}{1.30} & \scorestd{94.72}{0.11} & \scorestd{90.78}{0.13} & 83.06 \\
& PiSSA & 1.33M & \scorestd{61.08}{0.83} & \scorestd{90.52}{0.37} & \scorestd{91.42}{0.11} & \scorestd{73.29}{6.53} & \scorestd{93.50}{0.11} & \scorestd{90.58}{0.01} & 83.40 \\
& HydraLoRA & 1.66M & \scorestd{60.49}{0.72} & \scorestd{88.48}{0.65} & \scorestd{92.57}{0.15} & \scorestd{73.89}{0.42} & \scorestd{94.65}{0.24} & \scorestd{90.27}{0.09} & 83.39 \\
& MiSS & 0.66M & \scorestd{58.32}{1.55} & \scorestd{82.76}{1.36} & \scorestd{92.01}{0.16} & \scorestd{73.43}{1.25} & \scorestd{93.58}{0.20} & \scorestd{90.34}{0.09} & 81.74 \\
& Uni-LoRA & 0.44M & \scorestd{60.91}{0.96} & \scorestd{86.38}{0.75} & \scorestd{92.13}{0.18} & \scorestd{75.93}{2.56} & \scorestd{94.04}{0.41} & \scorestd{90.43}{0.08} & 83.30 \\
\multirow{-9}{*}{\rotatebox[origin=c]{90}{RoBERTa-base}} & \cellcolor{cyan!10}\textbf{CS-LoRA} & \cellcolor{cyan!10}\scalebox{0.92}[1]{\textbf{0.33M}} & \cellcolor{cyan!10}\scorestd{59.24}{1.00} & \cellcolor{cyan!10}\scorestd{89.13}{0.28} & \cellcolor{cyan!10}\scorestd{91.60}{0.18} & \cellcolor{cyan!10}\scorestd{76.77}{2.66} & \cellcolor{cyan!10}\scorestd{94.27}{0.23} & \cellcolor{cyan!10}\scorestd{90.08}{0.24} & \cellcolor{cyan!10}\scalebox{0.92}[1]{\textbf{83.52}} \\
\midrule
& LoRA & 3.54M & \scorestd{67.01}{0.73} & \scorestd{88.11}{0.99} & \scorestd{94.88}{0.17} & \scorestd{82.28}{0.96} & \scorestd{94.14}{0.33} & \scorestd{90.71}{0.57} & 86.19 \\
& SoRA & 3.54M & \scorestd{61.22}{1.02} & \scorestd{88.81}{0.86} & \scorestd{92.86}{0.97} & \scorestd{84.12}{0.72} & \scorestd{95.55}{0.50} & \scorestd{90.32}{0.73} & 85.48 \\
& LoRA-FA & 1.77M & \scorestd{65.21}{2.44} & \scorestd{88.40}{0.51} & \scorestd{94.34}{0.01} & \scorestd{81.95}{0.72} & \scorestd{96.02}{0.13} & \scorestd{91.06}{0.38} & 86.16 \\
& DoRA & 3.76M & \scorestd{65.99}{1.23} & \scorestd{88.36}{0.75} & \scorestd{91.71}{0.19} & \scorestd{86.04}{2.80} & \scorestd{94.25}{0.24} & \scorestd{92.24}{0.20} & 86.43 \\
& PiSSA & 3.54M & \scorestd{63.94}{0.07} & \scorestd{82.60}{1.31} & \scorestd{90.64}{2.20} & \scorestd{83.65}{1.89} & \scorestd{96.06}{0.59} & \scorestd{84.33}{1.92} & 83.54 \\
& HydraLoRA & 4.42M & \scorestd{66.72}{2.03} & \scorestd{89.54}{1.21} & \scorestd{93.72}{0.21} & \scorestd{80.48}{1.65} & \scorestd{94.02}{0.18} & \scorestd{91.92}{0.18} & 86.07 \\
& MiSS & 1.77M & \scorestd{66.93}{3.98} & \scorestd{83.20}{1.35} & \scorestd{94.74}{0.60} & \scorestd{82.71}{0.10} & \scorestd{95.18}{0.20} & \scorestd{92.22}{0.21} & 85.83 \\
& Uni-LoRA & 1.18M & \scorestd{64.71}{2.71} & \scorestd{81.70}{8.18} & \scorestd{93.98}{0.17} & \scorestd{82.78}{1.30} & \scorestd{95.68}{0.33} & \scorestd{90.74}{0.49} & 84.93 \\
\multirow{-9}{*}{\rotatebox[origin=c]{90}{RoBERTa-large}} & \cellcolor{cyan!10}\textbf{CS-LoRA} & \cellcolor{cyan!10}\scalebox{0.92}[1]{\textbf{0.88M}} & \cellcolor{cyan!10}\scorestd{64.97}{1.65} & \cellcolor{cyan!10}\scorestd{89.46}{0.65} & \cellcolor{cyan!10}\scorestd{94.47}{0.20} & \cellcolor{cyan!10}\scorestd{84.96}{0.75} & \cellcolor{cyan!10}\scorestd{96.01}{0.40} & \cellcolor{cyan!10}\scorestd{91.29}{0.31} & \cellcolor{cyan!10}\scalebox{0.92}[1]{\textbf{86.86}} \\
\bottomrule
\end{tabularx}
\end{table}

As shown in Table~\ref{tab:glue_results}, CS-LoRA achieves strong natural language understanding performance across both backbone scales with substantially fewer trainable parameters. On RoBERTa-base, CS-LoRA reaches an average GLUE score of 83.52 using one-quarter of LoRA's trainable parameters (0.33M vs.\ 1.33M), outperforming standard LoRA by 0.33 percentage points and also exceeding DoRA (83.06, 1.41M), PiSSA (83.40, 1.33M), and HydraLoRA (83.39, 1.66M). Compared with parameter-reduced baselines such as LoRA-FA and MiSS, CS-LoRA delivers gains of 0.67 and 1.78 percentage points while cutting the trainable parameter budget in half (0.33M vs.\ 0.66M). CS-LoRA achieves a higher average score than Uni-LoRA (83.52 vs.\ 83.30) while using 25\% fewer trainable parameters (0.33M vs.\ 0.44M). CS-LoRA also has the fewest trainable parameters among all compared methods.

The advantage becomes more pronounced when scaling to RoBERTa-large. CS-LoRA attains the highest average GLUE score of 86.86 among all evaluated methods with 0.88M trainable parameters, surpassing LoRA by 0.67 points (3.54M), DoRA by 0.43 points (3.76M), and LoRA-FA by 0.70 points (1.77M) while using one-quarter of LoRA's budget and half of LoRA-FA's. Notably, it also outperforms Uni-LoRA by 1.93 percentage points with roughly 25\% fewer trainable parameters (0.88M vs.\ 1.18M) and avoids the severe cross-seed instability observed in several baselines on individual tasks (e.g., Uni-LoRA on MRPC and MiSS on CoLA). This favorable balance of accuracy and training stability at larger scale is consistent with the conditioning effect of row-energy normalization in $\widetilde{A}_{\mathrm{str}}$, which keeps per-slot activation scales well-balanced during fine-tuning.
\subsection{Image Classification Tasks}
\label{sec:image_classification}

To evaluate the adaptation capability of CS-LoRA on image classification
tasks, we conducted experiments on eight image-classification datasets using
ViT-base and ViT-large. The results are reported in
Table~\ref{tab:vit_results}.

\begin{table}[pos=htbp]
\centering
\caption{Results on eight image-classification datasets using ViT-base and ViT-large (learning rate $=0.0001$). Task scores are reported as mean $\pm$ standard deviation over three seeds.}
\label{tab:vit_results}
\setlength{\tabcolsep}{0.8pt}
\renewcommand{\arraystretch}{1.08}
\fontsize{5.8}{6.6}\selectfont
\begin{tabularx}{\textwidth}{@{}c@{\hspace{4pt}} l c *{9}{Y}@{}}
\toprule
Model & Method & \#Params & CIFAR10 & CIFAR100 & DTD & StanfordCars & FGVC & OxfordPets & RESISC45 & EuroSAT & Average \\
\midrule
\multirow{9}{*}{\rotatebox[origin=c]{90}{ViT-base}} & LoRA & 0.30M & \scorestd{98.56}{0.05} & \scorestd{91.90}{0.19} & \scorestd{76.88}{0.62} & \scorestd{82.25}{0.49} & \scorestd{62.03}{0.58} & \scorestd{93.32}{0.26} & \scorestd{94.67}{0.21} & \scorestd{98.44}{0.09} & 87.26 \\
& SoRA & 0.30M & \scorestd{98.60}{0.03} & \scorestd{91.82}{0.17} & \scorestd{77.46}{0.49} & \scorestd{78.60}{0.55} & \scorestd{61.79}{0.61} & \scorestd{93.30}{0.20} & \scorestd{93.79}{0.18} & \scorestd{98.85}{0.06} & 86.78 \\
& LoRA-FA & 0.15M & \scorestd{98.69}{0.03} & \scorestd{91.84}{0.23} & \scorestd{78.16}{0.53} & \scorestd{75.40}{0.57} & \scorestd{59.64}{0.74} & \scorestd{94.04}{0.27} & \scorestd{85.40}{0.31} & \scorestd{98.50}{0.11} & 85.21 \\
& DoRA & 0.31M & \scorestd{98.69}{0.04} & \scorestd{91.97}{0.16} & \scorestd{78.24}{0.51} & \scorestd{83.06}{0.53} & \scorestd{61.97}{0.63} & \scorestd{93.66}{0.21} & \scorestd{90.05}{0.26} & \scorestd{98.97}{0.06} & 87.08 \\
& PiSSA & 0.30M & \scorestd{98.34}{0.05} & \scorestd{91.01}{0.25} & \scorestd{76.22}{0.73} & \scorestd{82.48}{0.61} & \scorestd{62.26}{0.66} & \scorestd{93.15}{0.24} & \scorestd{94.42}{0.23} & \scorestd{98.77}{0.09} & 87.08 \\
& HydraLoRA & 0.30M & \scorestd{98.80}{0.04} & \scorestd{92.31}{0.14} & \scorestd{78.12}{0.64} & \scorestd{80.97}{0.46} & \scorestd{59.01}{0.68} & \scorestd{93.95}{0.19} & \scorestd{94.33}{0.24} & \scorestd{98.90}{0.08} & 87.05 \\
& MiSS & 0.15M & \scorestd{98.48}{0.06} & \scorestd{91.06}{0.21} & \scorestd{76.10}{0.69} & \scorestd{77.21}{0.44} & \scorestd{55.88}{0.74} & \scorestd{92.97}{0.29} & \scorestd{92.74}{0.22} & \scorestd{98.44}{0.07} & 85.36 \\
& Uni-LoRA & 0.07M & \scorestd{98.68}{0.04} & \scorestd{92.22}{0.15} & \scorestd{78.37}{0.58} & \scorestd{78.60}{0.51} & \scorestd{53.05}{0.77} & \scorestd{93.05}{0.25} & \scorestd{93.48}{0.27} & \scorestd{98.68}{0.10} & 85.76 \\
\rowcolor{cyan!10}\cellcolor{white} & \textbf{CS-LoRA} & \scalebox{0.92}[1]{\textbf{0.07M}} & \scorestd{98.49}{0.05} & \scorestd{91.57}{0.18} & \scorestd{76.10}{0.57} & \scorestd{92.71}{0.39} & \scorestd{56.22}{0.72} & \scorestd{93.66}{0.23} & \scorestd{92.81}{0.19} & \scorestd{98.48}{0.09} & \scalebox{0.92}[1]{\textbf{87.51}} \\
\midrule
\multirow{9}{*}{\rotatebox[origin=c]{90}{ViT-large}} & LoRA & 0.79M & \scorestd{95.22}{0.08} & \scorestd{91.35}{0.19} & \scorestd{77.57}{0.53} & \scorestd{87.78}{0.47} & \scorestd{56.33}{0.74} & \scorestd{95.69}{0.31} & \scorestd{95.16}{0.28} & \scorestd{97.60}{0.09} & 87.09 \\
& SoRA & 0.79M & \scorestd{98.66}{0.04} & \scorestd{92.31}{0.18} & \scorestd{71.22}{0.59} & \scorestd{83.62}{0.44} & \scorestd{65.42}{0.84} & \scorestd{94.19}{0.23} & \scorestd{93.22}{0.16} & \scorestd{97.91}{0.08} & 87.07 \\
& LoRA-FA & 0.39M & \scorestd{96.89}{0.03} & \scorestd{93.05}{0.16} & \scorestd{77.65}{0.63} & \scorestd{82.70}{0.48} & \scorestd{60.56}{0.78} & \scorestd{94.44}{0.19} & \scorestd{94.66}{0.15} & \scorestd{96.70}{0.08} & 87.08 \\
& DoRA & 0.84M & \scorestd{97.83}{0.06} & \scorestd{89.79}{0.18} & \scorestd{73.05}{0.56} & \scorestd{85.37}{0.54} & \scorestd{55.86}{0.71} & \scorestd{92.73}{0.22} & \scorestd{94.48}{0.17} & \scorestd{98.88}{0.07} & 86.00 \\
& PiSSA & 0.79M & \scorestd{98.97}{0.05} & \scorestd{90.62}{0.21} & \scorestd{74.06}{0.76} & \scorestd{81.95}{0.63} & \scorestd{62.66}{0.88} & \scorestd{95.58}{0.24} & \scorestd{87.95}{0.18} & \scorestd{84.41}{0.14} & 84.52 \\
& HydraLoRA & 0.79M & \scorestd{99.02}{0.04} & \scorestd{91.87}{0.15} & \scorestd{75.81}{0.52} & \scorestd{85.98}{0.42} & \scorestd{56.82}{0.87} & \scorestd{90.43}{0.26} & \scorestd{95.51}{0.12} & \scorestd{98.94}{0.05} & 86.80 \\
& MiSS & 0.39M & \scorestd{95.45}{0.07} & \scorestd{95.09}{0.14} & \scorestd{75.90}{0.67} & \scorestd{82.79}{0.51} & \scorestd{63.14}{0.69} & \scorestd{94.70}{0.21} & \scorestd{89.80}{0.19} & \scorestd{97.20}{0.11} & 86.76 \\
& Uni-LoRA & 0.14M & \scorestd{96.09}{0.06} & \scorestd{93.29}{0.13} & \scorestd{72.11}{0.61} & \scorestd{84.38}{0.37} & \scorestd{62.84}{0.82} & \scorestd{94.46}{0.18} & \scorestd{95.11}{0.11} & \scorestd{98.87}{0.06} & 87.14 \\
\rowcolor{cyan!10}\cellcolor{white} & \textbf{CS-LoRA} & \scalebox{0.92}[1]{\textbf{0.20M}} & \scorestd{98.72}{0.04} & \scorestd{91.91}{0.15} & \scorestd{76.74}{0.54} & \scorestd{87.09}{0.41} & \scorestd{57.96}{0.73} & \scorestd{93.53}{0.20} & \scorestd{94.46}{0.13} & \scorestd{98.71}{0.06} & \scalebox{0.92}[1]{\textbf{87.39}} \\
\bottomrule
\end{tabularx}
\end{table}
\FloatBarrier
As shown in Table~\ref{tab:vit_results}, CS-LoRA achieves the highest average accuracy on both ViT-base and ViT-large while using roughly one-quarter of LoRA's trainable parameters. On ViT-base, CS-LoRA reaches an average accuracy of 87.51\% with 0.07M trainable parameters (25\% of LoRA's 0.30M budget), outperforming standard LoRA by 0.25 percentage points, DoRA and PiSSA by 0.43 points, HydraLoRA by 0.46 points, and SoRA by 0.73 points. Relative to other compact baselines, it exceeds Uni-LoRA, MiSS, and LoRA-FA by 1.75, 2.15, and 2.30 percentage points, respectively, supported by a substantial margin on fine-grained Stanford Cars recognition (92.71\%).

On ViT-large, CS-LoRA likewise leads all compared methods with an average accuracy of 87.39\% using 0.20M trainable parameters (one-quarter of LoRA's 0.79M budget and roughly half of LoRA-FA's 0.39M). It outperforms the closest competitor Uni-LoRA (87.14\%) by 0.25 percentage points, standard LoRA (87.09\%) by 0.30 points, LoRA-FA (87.08\%) by 0.31 points, and SoRA (87.07\%) by 0.32 points, with larger margins over HydraLoRA (+0.59), MiSS (+0.63), DoRA (+1.39), and PiSSA (+2.87). Across both backbone scales, CS-LoRA maintains low cross-seed variance and balanced accuracy across diverse visual domains.

\subsection{Mathematical Reasoning Tasks on Math10K}
\label{sec:math10k}

To evaluate CS-LoRA on mathematical reasoning, we conducted experiments under
the Math10K setting using LLaMA3-8B. Performance was evaluated on six
benchmarks: AddSub, MultiArith, SingleEq, SVAMP, GSM8K, and AQuA. The results
are reported in Table~\ref{tab:math10k_results}.

\begin{table}[pos=htbp]
\centering
\caption{Mathematical reasoning results under the Math10K setting using LLaMA3-8B. Benchmark scores are reported as mean $\pm$ standard deviation over three runs; the average is computed from the reported benchmark means.}
\label{tab:math10k_results}
\renewcommand{\arraystretch}{1.15}
\fontsize{7.8}{9.0}\selectfont
\setlength{\tabcolsep}{1.5pt}
\renewcommand{\scorestd}[2]{\makebox[2.25em][r]{#1}{\fontsize{5.6}{6.5}\selectfont\makebox[2.35em][l]{$\pm$#2}}}
\begin{tabularx}{\textwidth}{@{}c l c *{6}{Y} c@{}}
\toprule
Model & Method & \#Params & AddSub & MultiArith & SingleEq & SVAMP & GSM8K & AQuA & Avg \\
\midrule
& LoRA & 4.72M & \scorestd{88.61}{1.42} & \scorestd{95.00}{1.04} & \scorestd{94.88}{0.63} & \scorestd{79.90}{1.43} & \scorestd{70.51}{0.63} & \scorestd{28.92}{0.73} & 76.30 \\
& SoRA & 4.72M & \scorestd{88.61}{1.31} & \scorestd{95.33}{1.18} & \scorestd{94.69}{0.74} & \scorestd{79.50}{1.17} & \scorestd{55.47}{0.85} & \scorestd{31.10}{0.82} & 74.12 \\
& LoRA-FA & 1.57M & \scorestd{85.32}{1.63} & \scorestd{87.17}{1.36} & \scorestd{91.14}{0.88} & \scorestd{78.60}{1.32} & \scorestd{68.46}{0.72} & \scorestd{28.35}{0.91} & 73.17 \\
& DoRA & 4.92M & \scorestd{87.85}{1.75} & \scorestd{95.67}{0.93} & \scorestd{94.29}{1.12} & \scorestd{80.40}{1.48} & \scorestd{70.20}{0.74} & \scorestd{29.92}{1.14} & 76.39 \\
& PiSSA & 4.72M & \scorestd{87.34}{1.49} & \scorestd{95.67}{1.29} & \scorestd{93.11}{0.45} & \scorestd{78.90}{0.92} & \scorestd{71.04}{0.62} & \scorestd{27.17}{0.76} & 75.54 \\
& HydraLoRA & 4.72M & \scorestd{87.85}{1.35} & \scorestd{97.00}{0.89} & \scorestd{92.13}{1.03} & \scorestd{80.00}{0.91} & \scorestd{70.58}{0.69} & \scorestd{25.20}{1.08} & 75.46 \\
& MiSS & 1.57M & \scorestd{90.13}{1.18} & \scorestd{95.00}{1.13} & \scorestd{96.46}{0.52} & \scorestd{78.90}{1.15} & \scorestd{69.22}{0.71} & \scorestd{25.98}{0.84} & 75.95 \\
& Uni-LoRA & 2.36M & \scorestd{85.82}{1.52} & \scorestd{94.67}{1.25} & \scorestd{89.17}{0.81} & \scorestd{77.60}{1.29} & \scorestd{67.70}{0.64} & \scorestd{27.56}{0.99} & 73.75 \\
\addlinespace[2pt]
\multirow{-9}{*}{\rotatebox[origin=c]{90}{LLaMA3-8B}} & \cellcolor{cyan!10}\textbf{CS-LoRA} & \cellcolor{cyan!10}\scalebox{0.92}[1]{\textbf{0.79M}} & \cellcolor{cyan!10}\scorestd{87.85}{1.21} & \cellcolor{cyan!10}\scorestd{97.00}{0.88} & \cellcolor{cyan!10}\scorestd{94.69}{0.61} & \cellcolor{cyan!10}\scorestd{78.80}{0.98} & \cellcolor{cyan!10}\scorestd{70.51}{0.65} & \cellcolor{cyan!10}\scorestd{29.92}{0.81} & \cellcolor{cyan!10}\scalebox{0.92}[1]{\textbf{76.46}} \\
\bottomrule
\end{tabularx}
\end{table}

As shown in Table~\ref{tab:math10k_results}, CS-LoRA achieves the best accuracy--parameter trade-off on mathematical reasoning. Using only 0.79M trainable parameters---one-sixth of LoRA (4.72M) and roughly one-sixth of DoRA (4.92M)---CS-LoRA attains the highest overall average accuracy of 76.46\%, surpassing LoRA (76.30\%) by 0.16 percentage points and the strongest baseline DoRA (76.39\%) by 0.07 percentage points. Across individual benchmarks, CS-LoRA reaches 97.00\% on MultiArith (tying HydraLoRA for the highest score and exceeding LoRA by 2.00 percentage points), improves over LoRA by 1.00 percentage point on AQuA (29.92\% vs.\ 28.92\%), and matches LoRA on GSM8K (70.51\%).

The advantage is even clearer when compared against other compact PEFT baselines. Using half the trainable parameters of LoRA-FA and MiSS (0.79M vs.\ 1.57M), CS-LoRA outperforms LoRA-FA (73.17\%) by 3.29 percentage points and MiSS (75.95\%) by 0.51 percentage points, while also surpassing Uni-LoRA (73.75\%, 2.36M) by 2.71 percentage points with one-third of its parameter budget. In particular, the substantial margin over LoRA-FA highlights the benefit of task-gradient structured input aggregation and selective output sparsification over random frozen projections for parameter-efficient mathematical reasoning.

\subsection{Commonsense Reasoning Tasks on Commonsense170K}
\label{sec:commonsense170k}

To evaluate CS-LoRA on commonsense reasoning, we conducted experiments under
the Commonsense170K setting using LLaMA3-8B. Performance was evaluated on
eight benchmarks: OpenBookQA, ARC-Challenge, WinoGrande, PIQA, Social IQa,
ARC-Easy, BoolQ, and HellaSwag. The results are reported in
Table~\ref{tab:commonsense170k_results}.

As shown in Table~\ref{tab:commonsense170k_results}, CS-LoRA achieves the highest average accuracy of 85.76\% among all evaluated methods while using only 0.79M trainable parameters--one-sixth of LoRA and roughly 16\% of DoRA. It outperforms LoRA, DoRA, and SoRA by 0.56, 0.48, and 0.45 percentage points, respectively, and exceeds MiSS by 1.26 points. Compared with LoRA-FA, CS-LoRA delivers a 3.45-point gain while requiring only half as many trainable parameters, confirming that structured input aggregation paired with importance-guided output sparsification preserves task-critical capacity that naive factor freezing loses.
\begin{table}[pos=htbp]
\centering
\caption{Commonsense reasoning results under the Commonsense170K setting using LLaMA3-8B. Benchmark scores are reported as mean $\pm$ standard deviation over three runs; the average is computed from the reported benchmark means.}
\label{tab:commonsense170k_results}
\renewcommand{\arraystretch}{1.15}
\fontsize{6.8}{7.8}\selectfont
\setlength{\tabcolsep}{1.2pt}
\renewcommand{\scorestd}[2]{\makebox[2.20em][r]{#1}{\fontsize{4.8}{5.6}\selectfont\makebox[2.30em][l]{$\pm$#2}}}
\begin{tabularx}{\textwidth}{@{}c l c *{8}{Y} c@{}}
\toprule
Model & Method & \#Params & OBQA & ARC-C & WinoG & PIQA & SIQA & ARC-E & BoolQ & Hella & Avg \\
\midrule
& LoRA & 4.72M & \scorestd{86.60}{0.78} & \scorestd{80.80}{0.83} & \scorestd{85.71}{0.82} & \scorestd{88.06}{0.61} & \scorestd{81.63}{1.07} & \scorestd{93.39}{0.96} & \scorestd{72.42}{0.28} & \scorestd{92.96}{0.68} & 85.20 \\
& SoRA & 4.72M & \scorestd{86.40}{0.85} & \scorestd{80.89}{0.77} & \scorestd{86.27}{0.76} & \scorestd{88.74}{0.53} & \scorestd{81.22}{1.12} & \scorestd{93.39}{0.88} & \scorestd{72.87}{0.23} & \scorestd{92.71}{0.62} & 85.31 \\
& LoRA-FA & 1.57M & \scorestd{84.00}{1.04} & \scorestd{79.95}{1.12} & \scorestd{80.56}{1.05} & \scorestd{84.60}{0.75} & \scorestd{79.23}{1.31} & \scorestd{91.41}{1.09} & \scorestd{68.44}{0.36} & \scorestd{90.28}{0.81} & 82.31 \\
& DoRA & 4.92M & \scorestd{86.00}{0.91} & \scorestd{81.99}{0.72} & \scorestd{86.26}{0.93} & \scorestd{88.68}{0.67} & \scorestd{80.60}{0.92} & \scorestd{93.27}{1.04} & \scorestd{72.78}{0.26} & \scorestd{92.67}{0.56} & 85.28 \\
& PiSSA & 4.72M & \scorestd{85.00}{0.64} & \scorestd{82.94}{0.94} & \scorestd{85.32}{0.78} & \scorestd{88.36}{0.52} & \scorestd{79.99}{1.24} & \scorestd{93.81}{0.79} & \scorestd{72.14}{0.33} & \scorestd{91.39}{0.75} & 84.87 \\
& HydraLoRA & 4.72M & \scorestd{85.60}{0.81} & \scorestd{80.72}{0.86} & \scorestd{83.90}{0.97} & \scorestd{88.08}{0.64} & \scorestd{79.84}{1.16} & \scorestd{93.01}{0.91} & \scorestd{70.86}{0.32} & \scorestd{90.37}{0.72} & 84.05 \\
& MiSS & 1.57M & \scorestd{85.20}{0.74} & \scorestd{80.63}{0.91} & \scorestd{86.19}{0.86} & \scorestd{87.60}{0.58} & \scorestd{81.42}{1.03} & \scorestd{91.41}{1.02} & \scorestd{71.28}{0.30} & \scorestd{92.28}{0.64} & 84.50 \\
& Uni-LoRA & 2.36M & \scorestd{85.00}{0.87} & \scorestd{81.91}{0.81} & \scorestd{84.37}{0.92} & \scorestd{87.10}{0.71} & \scorestd{80.19}{1.19} & \scorestd{92.80}{0.87} & \scorestd{71.68}{0.35} & \scorestd{90.09}{0.77} & 84.14 \\
\addlinespace[2pt]
\multirow{-9}{*}{\rotatebox[origin=c]{90}{LLaMA3-8B}} & \cellcolor{cyan!10}\textbf{CS-LoRA} & \cellcolor{cyan!10}\scalebox{0.92}[1]{\textbf{0.79M}} & \cellcolor{cyan!10}\scorestd{87.00}{0.68} & \cellcolor{cyan!10}\scorestd{82.42}{0.66} & \cellcolor{cyan!10}\scorestd{87.61}{0.74} & \cellcolor{cyan!10}\scorestd{88.63}{0.51} & \cellcolor{cyan!10}\scorestd{82.14}{0.94} & \cellcolor{cyan!10}\scorestd{92.89}{0.83} & \cellcolor{cyan!10}\scorestd{71.96}{0.20} & \cellcolor{cyan!10}\scorestd{93.45}{0.54} & \cellcolor{cyan!10}\scalebox{0.92}[1]{\textbf{85.76}} \\
\bottomrule
\end{tabularx}
\end{table}
\FloatBarrier
Across individual benchmarks, CS-LoRA ranks first on four of the eight tasks--OpenBookQA, WinoGrande, Social IQa, and HellaSwag--and remains closely competitive on ARC-Challenge and PIQA. Together with its consistently tight cross-seed standard deviations, these results demonstrate that CS-LoRA provides a substantially better efficiency--performance trade-off for commonsense reasoning.

\subsection{Ablation Study}
\label{sec:ablation}

\begin{figure}[pos=htbp]
    \centering
    \includegraphics[width=0.98\textwidth]{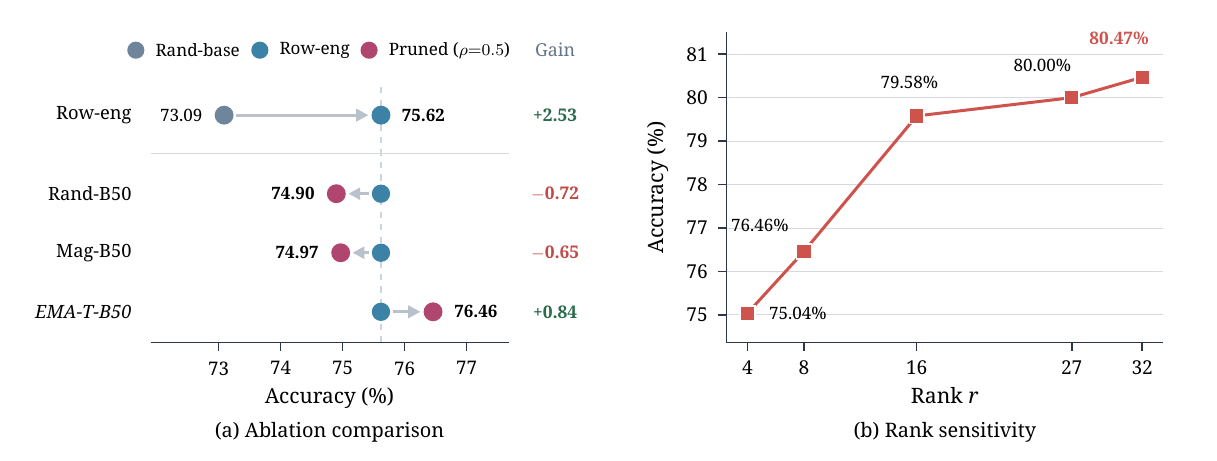}

\caption{Ablation and rank sensitivity results on Math10K using LLaMA3-8B. (a) Component ablation: the top row compares structured input aggregation (\texttt{Row-eng}, 75.62\%) against the random baseline (\texttt{Rand-base}, 73.09\%), while the lower three rows compare 50\% output-pruning criteria (\texttt{Rand-B50}, \texttt{Mag-B50}, and \texttt{EMA-T-B50}) against the unpruned \texttt{Row-eng} reference (vertical dashed line), with percentage-point changes reported in the Gain column. (b) Rank sensitivity of the Top-2 row-energy configuration ($\rho=0.5$), where accuracy increases monotonically with rank $r$ and reaches 80.47\% at $r=32$.}
    \label{fig:ablation_results}

\end{figure}

We ablate the input-side structure and output-pruning rules on Math10K using LLaMA3-8B, inheriting the optimization and 4-bit NF4 configuration from Section~\ref{sec:exp_settings} ($r=8$, $\beta=0.9$, $150$ dense warm-up steps); Figure~\ref{fig:ablation_results}(a) summarizes the evaluated variants.

\raggedbottom
As shown in Fig.~\ref{fig:ablation_results}(a), replacing random fixed projections (\texttt{Rand-base}, $73.09\%$) with gradient-guided grouping, Top-$2$ overlapping assignment, and row-energy normalization (\texttt{Row-eng}, without output pruning) raises accuracy to $75.62\%$ ($+2.53$ percentage points), confirming the benefit of structured input aggregation. Relative to this unpruned \texttt{Row-eng} reference, imposing $50\%$ output retention ($\rho=0.5$) with naive pruning rules degrades performance, dropping accuracy to $74.90\%$ ($-0.72$ points) under random pruning (\texttt{Rand-B50}) and $74.97\%$ ($-0.65$ points) under magnitude pruning (\texttt{Mag-B50}). In contrast, EMA-Taylor selection (\texttt{EMA-T-B50}) further improves accuracy to $76.46\%$ ($+0.84$ points over \texttt{Row-eng}), exceeding \texttt{Mag-B50} by $1.49$ points, \texttt{Rand-B50} by $1.56$ points, and \texttt{Rand-base} by $3.37$ points overall. These comparisons indicate that structured input grouping provides a strong baseline, while the additional gain from output sparsification arises from importance-aware selection rather than sparsity itself.

\subsubsection{Rank Sensitivity under Top-2 Row-Energy Grouping}
\label{sec:rank_sensitivity}

We further evaluate the sensitivity of CS-LoRA to the nominal rank budget $r \in \{4, 8, 16, 27, 32\}$ under the Math10K setup in Section~\ref{sec:exp_settings}. Across all runs, we keep Top-$2$ overlapping assignment, row-energy normalization, and $50\%$ output retention ($\rho=0.5$) fixed while varying only $r$. The resulting scaling curve is shown in Fig.~\ref{fig:ablation_results}(b).

In addition to the standard power-of-two schedule ($r \in \{4, 8, 16, 32\}$, corresponding to 0.39M, 0.79M, 1.57M, and 3.15M active trainable parameters), we include an intermediate probe at $r=27$ (2.65M parameters) to examine the onset of diminishing returns between $r=16$ and $r=32$. Accuracy scales monotonically across the tested rank budgets, climbing by $5.43$ percentage points from $75.04\%$ at $r=4$ to $80.47\%$ at $r=32$. The most pronounced gain occurs in the low-rank regime between $r=8$ ($76.46\%$) and $r=16$ ($79.58\%$, matching the 1.57M trainable budget of LoRA-FA and MiSS), contributing $+3.12$ percentage points---more than half of the total improvement. Beyond $r=16$, marginal returns taper sharply, adding $0.42$ points at $r=27$ ($80.00\%$) and $0.47$ points at $r=32$ ($80.47\%$). Because the active parameter count grows linearly with $r$, modest rank expansions yield the highest return in the low-rank regime before approaching saturation at larger budgets.

\subsubsection{Adaptation-Location Analysis}
\label{sec:adaptation_location_spectrum}
\begin{figure}[pos=htbp]
\centering
\includegraphics[width=0.98\textwidth]{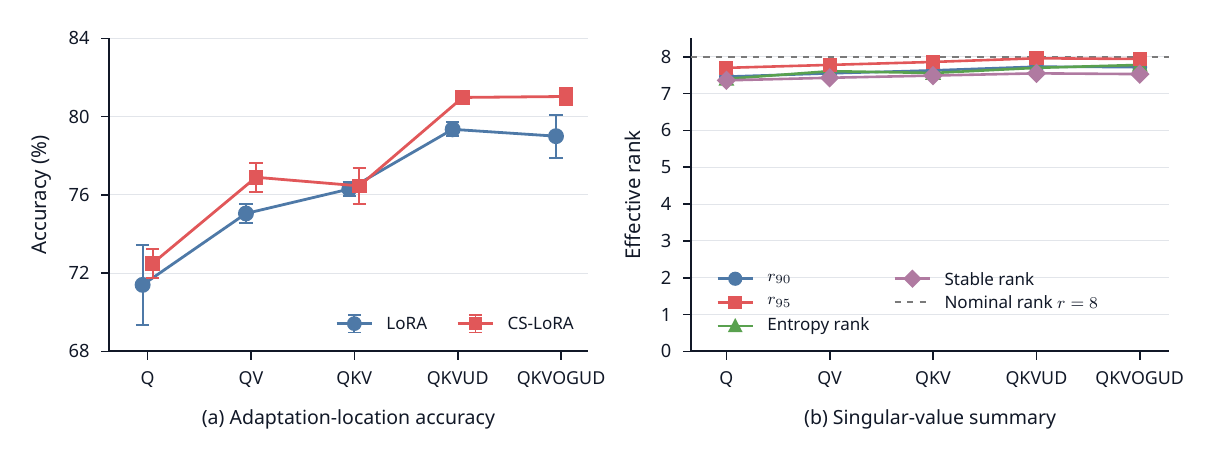}
\caption{Adaptation-location performance and singular-value structure across multiple random seeds. (a) Mean accuracy with standard-deviation error bars for LoRA and CS-LoRA. (b) Mean effective-rank statistics of CS-LoRA with nominal rank $r=8$ and a 50\% sparse output mapping.}
\label{fig:adaptation_spectrum}
\end{figure}

To examine how module placement affects adaptation, we compare LoRA and CS-LoRA across five progressively broader target projection sets---Q, QV, QKV, QKVUD, and QKVOGUD---under the Math10K configuration in Section~\ref{sec:exp_settings}. Figure~\ref{fig:adaptation_spectrum}(a) summarizes the resulting mean accuracy and standard deviation for each configuration.

As shown in Fig.~\ref{fig:adaptation_spectrum}(a), CS-LoRA achieves a higher mean accuracy than LoRA across every evaluated projection setting, rising from $72.52\%$ (vs.\ $71.41\%$ for LoRA) under Q to $81.02\%$ (vs.\ $78.98\%$) under QKVOGUD, and reaching $76.46\%$ (vs.\ $76.30\%$) under the default QKV setting. This yields improvements of $1.11$, $1.84$, $0.16$, $1.62$, and $2.04$ percentage points for Q, QV, QKV, QKVUD, and QKVOGUD, respectively. The largest gain occurs under QKVOGUD, whereas the margin under QKV is relatively modest. In addition, CS-LoRA exhibits lower variance for Q, QKVUD, and QKVOGUD, while showing slightly higher variation for QV and QKV. Overall, these results confirm that CS-LoRA's advantage generalizes across diverse projection combinations, with accuracy peaking and variance remaining low when adapting the full set of attention and MLP projections.

To examine how effectively the nominal low-rank space is utilized, we further analyze the singular-value spectrum of the learned updates. Let $\sigma_1 \ge \dots \ge \sigma_r \ge 0$ and $p_i = \sigma_i^2 / \sum_{u=1}^{r} \sigma_u^2$. We report the energy rank $r_\eta = \min\{k : \sum_{i=1}^k p_i \ge \eta\}$ for $\eta \in \{0.90, 0.95\}$, the entropy rank $r_{\mathrm{ent}} = \exp(-\sum_{i=1}^{r} p_i \log p_i)$, and the stable rank $r_{\mathrm{st}} = \sum_{i=1}^{r} \sigma_i^2 / \sigma_1^2$. As shown in Fig.~\ref{fig:adaptation_spectrum}(b), all four effective-rank metrics consistently stay above $7.3$ and closely approach the nominal rank $r = 8$ across all adaptation locations. In particular, $r_{95}$ increases from approximately $7.7$ under Q to nearly $8.0$ under QKVUD and QKVOGUD, while $r_{90}$ and $r_{\mathrm{ent}}$ track closely between $7.4$ and $7.8$, and $r_{\mathrm{st}}$ remains tightly concentrated around $7.4$--$7.5$. These spectral results demonstrate that even with a fixed structured $A$ and a $50\%$ sparse output mapping $B$, CS-LoRA avoids rank collapse and achieves near-full utilization of its nominal rank-$8$ capacity, expanding slightly further as more projections are adapted in alignment with the observed accuracy gains.

\FloatBarrier

\subsection{Discussion: Practical Efficiency and Limitations}
\label{sec:discussion}

\subsubsection{Calibration overhead and deployment trade-offs}

Constructing $\widetilde{A}_{\mathrm{str}}$ introduces a one-time calibration pass prior to fine-tuning---comprising gradient-signature extraction, channel grouping, and activation-energy estimation---whose cost scales with the calibration budget and the number of adapted layers. During fine-tuning, output sparsification is implemented with a masked dense tensor; as a result, the reduced active-parameter count governs effective capacity and compact storage footprint rather than yielding proportional reductions in training-time memory or runtime.

At deployment, CS-LoRA offers a clean trade-off between latency and multi-task storage. Merging $\Delta W$ into $W_0$ preserves the original dense backbone computation with zero additional inference overhead. For unmerged multi-task serving, the output factor is exported as a compact tuple of retained values and indices and executed via indexed gathering and accumulation, where realized throughput is shaped by tensor geometry and hardware indexing efficiency.

\label{sec:adaptation_location}
\subsubsection{Scope and limitations}
Our current formulation allocates a uniform nominal rank $r$ and output
retention density $\rho$ across all adapted layers and projection types. As
indicated by the adaptation-location spectral analysis in
Section~\ref{sec:adaptation_location_spectrum}, different layers and projections
exhibit varying effective-rank utilization, suggesting that adaptive
layer-wise budget allocation could yield further gains. In addition, the
calibration-driven structure assumes access to a small task-representative
calibration split; extending CS-LoRA to online or continual-learning regimes
where the task distribution shifts dynamically remains an open direction for
future work without requiring repeated full recalibration passes.

\section{Conclusion}\label{sec13}

We presented CS-LoRA, a two-sided structured low-rank adaptation framework that pairs gradient-guided overlapping input-channel aggregation with importance-based selective output mapping. By explicitly exploiting task-induced input correlations and non-uniform output importance, CS-LoRA removes structural redundancy in dense adapters while preserving exact weight merging for zero-latency inference. Across language understanding, vision, and reasoning benchmarks, CS-LoRA surpasses standard LoRA in average performance across all six benchmark suites at a fraction of the post-pruning trainable parameter budget--achieving gains of 0.67 points on RoBERTa-large and 0.25 points on ViT-base with roughly one-quarter the parameters, and improving LLaMA3-8B accuracy by 0.16 points on Math10K and 0.56 points on Commonsense170K with one-sixth the parameters. More broadly, our results demonstrate that organizing how low-rank updates are structured, rather than relying solely on dense projections, provides an effective and generalizable path toward compact foundation-model adaptation.

\input{declarations}
\bibliographystyle{cas-model2-names}
\bibliography{references}
\end{document}

%% file: authors.tex
\author[1]{Jinglun Yu}

\author[2]{Yihao Ouyang}
\cormark[1]
\ead{yihaoouyang@163.com}

\author[1]{Yichen Li}

\author[1]{Zixuan Yuan}

\author[1]{Zihao Wu}

\author[1]{Yuanquan Wang}
\cormark[2]
\ead{2015014@hebut.edu.cn}

\affiliation[1]{organization={School of Artificial Intelligence and Data Science, Hebei University of Technology},
                city={Tianjin},
                postcode={300401},
                country={China}}

\affiliation[2]{organization={Huazhong University of Science and Technology},
                city={Wuhan},
                postcode={430074},
                country={China}}

\cortext[cor1]{Corresponding author.}
\cortext[cor2]{Corresponding author.}

%% file: declarations.tex
% These factual statements require confirmation by the authors.
\section*{CRediT authorship contribution statement}
\textbf{Jinglun Yu}: Conceptualization, Methodology, Software, Validation, Formal analysis, Investigation, Data curation, Writing -- original draft, Visualization.
\textbf{Yihao Ouyang}: Conceptualization, Methodology, Supervision, Writing -- review \& editing.
\textbf{Yichen Li}: Investigation, Validation, Writing -- review \& editing.
\textbf{Zixuan Yuan}: Writing -- review \& editing.
\textbf{Zihao Wu}: Writing -- review \& editing.
\textbf{Yuanquan Wang}: Supervision, Resources, Project administration, Writing -- review \& editing.

\section*{Declaration of competing interest}
The authors declare that they have no known competing financial
interests or personal relationships that could have appeared to influence
the work reported in this paper.

\section*{Funding}
This work was supported in part by the National Natural Science Foundation of China (Grant: 62472142), and in part by the Jing-Jin-Ji Incorporation Project of the Natural Science Foundation of Hebei Province (Grant: H2024202009). 

\section*{Data availability}
The core implementation of CS-LoRA, the LLaMA-3-8B training and evaluation
code for mathematical and commonsense reasoning, and the configurations for
the adapter placement experiments are available at
\url{https://github.com/yu13424174161-dotcom/CS-LoRA}.
\section*{Declaration of generative AI and AI-assisted technologies in the manuscript preparation process}
During the preparation of this work the authors used generative AI tools in order to polish the language and improve the readability of the manuscript. After using these tools, the authors reviewed and edited the content as needed and take full responsibility for the content of the published article.